%% file: main.tex
\PassOptionsToPackage{table}{xcolor}
\documentclass[10pt,a4paper,logo]{qwen}
\input{math_commands.tex}

\definecolor{qwenblue}{RGB}{79,174,211}
\definecolor{qwenpurple}{RGB}{77,58,227}
\hypersetup{
    breaklinks,
    citecolor=qwenpurple,
    colorlinks=true,
    linkcolor=qwenpurple,
    urlcolor=qwenblue
}
\usepackage[sort&compress]{natbib}
\usepackage{multirow}
\usepackage{float}
\usepackage{algorithm}
\usepackage{algorithmic}
\usepackage{longtable}
\usepackage{array}
\usepackage{wrapfig}
\usepackage{needspace}
\usepackage{afterpage}
\newsavebox{\tabA}
\newsavebox{\tabB}
\newsavebox{\tabC}
\newsavebox{\tabD}
\newlength{\wrapw}
\newlength{\wtabtopA}
\newlength{\wtabpadA}
\newlength{\wtabtopB}
\newlength{\wtabpadB}
\newlength{\wtabtop}
\newlength{\wtabtopp}

\newcolumntype{L}{>{\raggedright\arraybackslash}X}
\newcolumntype{Y}{>{\centering\arraybackslash}X}

\renewcommand{\eqref}[1]{\textup{(\ref{#1})}}

\setcitestyle{numbers,square,citesep={,}}

\newtheorem{theorem}{Theorem}
\newtheorem{lemma}{Lemma}
\newtheorem{corollary}{Corollary}

\title{CHALICE: Hardware-Legal Code and Scale\\
Optimization for FP4 Quantization}

\author[1]{Hongyaoxing Gu\textsuperscript{*}}
\author[1]{Keke Li\textsuperscript{*}}
\author[1]{Zhuoyuan Wu\textsuperscript{*}}
\author[1]{Hengrui Ma}
\author[1]{Ruilin Hu}
\author[1]{Jun Zhang\textsuperscript{\ensuremath{\dagger}}}
\author[1]{Xinle Du\textsuperscript{\ensuremath{\dagger}}}
\author[1]{Ge Shuang}
\author[1]{Lei Chen}
\author[1]{Yue Li}
\author[1]{Mingcheng Wan}
\affil[1]{Qwen Business Unit of Alibaba}
\renewcommand{\authorfootnote}{\textsuperscript{*}Equal contribution.\quad \textsuperscript{\ensuremath{\dagger}}Corresponding author.}

\begin{abstract}
Post-training quantization (PTQ) compresses large language model weights to 4 bits, sharing one low-precision scale across a small block in MXFP4 and NVFP4: E8M0 for MXFP4, E4M3 plus an FP32 multiplier for NVFP4. That scale cannot be optimized continuously and rounded afterwards, because a new scale moves the boundary that decides the codes and new codes move the best scale. We present \textbf{CHALICE}, which optimizes the deployable configuration---codes, stored scales, and global multiplier---under one frozen quadratic objective on the layer output, for symmetric and asymmetric calibration alike. Existing PTQ algorithms generate candidates; one criterion accepts them. The global multiplier is solved in closed form per candidate, an incremental verifier scores candidates exactly at a cost quadratic in the move support rather than in the layer, and a coupled sweep over codes and scales returns an $\varepsilon$-locally optimal configuration on a declared neighborhood. Across ten model--format blocks (three Qwen, two Llama-3.1), perplexity stays within 0.09 of the strongest baseline in eight, and CHALICE leads the average in four blocks and AIME25 in three, by up to 2.6 points on Qwen3.5-9B at NVFP4; an ablation there lowers calibration layer loss from 3.82 to 3.13 and WikiText-2 perplexity from 9.28 to 8.81.
\end{abstract}

\begin{document}
\linespread{0.97}\selectfont

\maketitle

\section{Introduction}
\label{sec:intro}

\begin{wrapfigure}{r}{0.5\linewidth}
\centering
{\setlength{\fboxsep}{0pt}\setlength{\fboxrule}{0.4pt}%
\fbox{\includegraphics[width=\dimexpr\linewidth-2\fboxrule\relax]{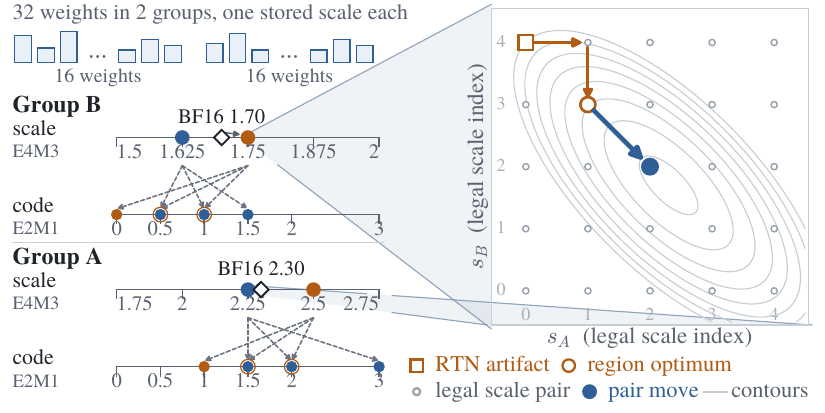}}}%
\vspace{-6pt}
\caption{\textbf{One stored scale is a discrete coordinate.} In each 16-weight region the BF16 optimum falls between two adjacent E4M3 values, and that choice is the rounding boundary: the same 16 weights take different E2M1 codes. Right, two coupled regions: per-region descent stops at the per-region optimum (brown), one pair move (blue) still helps. Values illustrative.}
\label{fig:teaser}
\end{wrapfigure}

Quantization is a common strategy for deploying large language models. For integer formats the usual recipe works: solve the scale in continuous space, project it, and keep the deployed scale in FP16. MXFP4 and NVFP4 remove that freedom. One E8M0 scale per 32 weights, or one E4M3 scale per 16 weights plus a single FP32 multiplier per tensor, is written into the artifact, so a continuous optimum that misses these alphabets has to be rounded onto them. Rotation and rescaling, the standard remedy for INT4 outliers~\citep{ref26,ref27}, move energy between channels but leave the choice of legal FP4 scale to the quantizer: the alphabet is unchanged, and each new scale moves the boundary that decides the codes.

Recently, one line of work enumerates the legal scales inside one microblock and refines that search with diagonal proxies, candidate comparison and format-aware initialization~\citep{ref1,ref2,ref9,ref12,ref8}. Another keeps a within-block Hessian approximation that ignores the cross-region coupling~\citep{ref15,ref16,ref25}. A third still alternates codes and scales under a weight-space MSE~\citep{ref3}, and a fourth learns scales end to end instead of searching them~\citep{ref5}. The methods differ in what they approximate; the difficulty is the same. Either the criterion is built for one region, or the search is replaced by end-to-end training, and in neither case is a discrete choice judged by the layer output the regions produce together.

On native FP4 the variable is the whole quantized configuration: codes, scales, global multiplier and layout. Per-weight MSE inside one microblock stays easy, since the legal scales can be enumerated; the difficulty begins with data-aware PTQ. The objective $\lVert\widehat W X_c-Y_{\mathrm{ref}}\rVert_F^2$ has off-diagonal Hessian entries that couple different scale-sharing regions. We ask: \textbf{\emph{can we improve accuracy without changing the native FP4 format, by optimizing the deployable configuration itself under one objective on the layer output, deciding its parts together rather than one region at a time?}}

\noindent\textbf{What one stored scale decides.} Figure~\ref{fig:teaser} shows this on a 32-weight slice of one row. In each 16-weight region the BF16 optimum sits between two adjacent E4M3 values, and the candidates are not interchangeable: the stored scale is the rounding boundary, so the same 16 weights take different E2M1 codes, and new codes move the best scale. A written scale is therefore one coordinate of the configuration, and a layer of $K$ regions is a grid over those coordinates: descent stops at the per-region optimum, while the tilted contours still leave a lower configuration one \emph{pair} move away. The three difficulties below are three faces of that fact.

\noindent Three difficulties stand in the way. \textbf{The NV local/global hierarchy:} scoring local candidates under an outdated global multiplier makes candidate comparisons unreliable. \textbf{Full-Hessian coupling:} off-diagonal Hessian entries couple different scale-sharing regions, so per-block independent search is not equivalent to search on the joint objective. \textbf{An oversized joint feasible set:} legal scales, codes, and error-compensation proposals combine into a set that cannot be enumerated exhaustively layer-wide.

\begin{wrapfigure}[12]{r}{0.4\linewidth}
\vspace{-3.4pt}
\centering
\includegraphics[width=\linewidth]{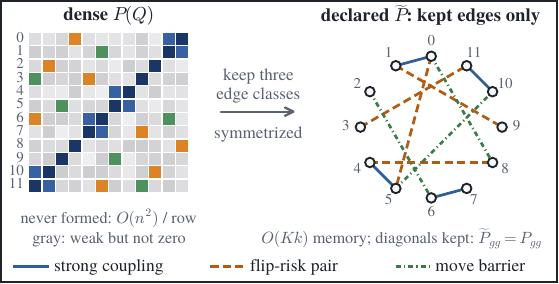}
\captionsetup{singlelinecheck=false,font=small}
\captionof{figure}{\textbf{Sparse coupling graph:} kept edges between scale-sharing regions, with the dropped part bounded by Theorem~\ref{thm:1}.}
\label{fig:coupling}
\end{wrapfigure}

\noindent\textbf{Our approach.} CHALICE answers all three inside one coupled sweep, one module per difficulty. An analytic global-multiplier profile (\S\ref{sec:m1}) removes the NV hierarchy: every candidate is compared under its own deployable multiplier. An exact incremental verifier (\S\ref{sec:m2}) keeps the full Hessian coupling and yields the conditionally optimal rule for a code coordinate. A coupled native-format sweep (\S\ref{sec:m3}) never enumerates the oversized joint set, spending its budget on coordinates, pairs and superblocks through a sparse coupling graph (Figure~\ref{fig:coupling}), with a bound on the scoring error over the retained support.

We make three contributions:
\begin{itemize}[itemsep=0pt, topsep=0pt, leftmargin=19pt]
\item[(1)] \textit{Analytic, per-candidate computation of the deployable conditionally optimal global multiplier (Obs.~1 $\rightarrow$ \S\ref{sec:m1})}: with codes and local scales fixed, at most the two deployable FP32 values bracketing the continuous optimum have to be compared, together with the format boundaries (Lemma~\ref{lem:1}, Corollary~\ref{cor:1}). One multiplier update per round is replaced by one comparison per candidate.

\item[(2)] \textit{Exact incremental verification that keeps off-diagonal coupling, and joint revisiting of codes / scales (Obs.~2 $\rightarrow$ \S\ref{sec:m2}, \S\ref{sec:m3})}: the verifier scores a move at a cost quadratic in its support and reproduces direct recomputation in exact arithmetic (Eqs.~\eqref{eq:7}, \eqref{eq:8}). Codes and scales are then revisited jointly under native legal constraints (Eq.~\eqref{eq:9}), with the scoring error over the retained support bounded (Theorem~\ref{thm:1}).
\item[(3)] \textit{End-to-end validation on five models, from 8B to a 125B MoE}: both formats, ten model--format blocks in total, benchmarked against GPTQ, SOAR and a legal RTN artifact (\S\ref{sec:exp}). CHALICE leads the accuracy average in four of the ten blocks, leads AIME25 in three, and stays within 0.09 PPL of the best baseline in eight.
\end{itemize}

\section{Problem Formulation and Motivation}
\label{sec:method_overview}

CHALICE has three modules: an analytic global-multiplier profile, an exact incremental verifier, and a coupled native-format sweep. \S\ref{sec:model} fixes the formulation, \S\ref{sec:motiv} derives the requirements behind the modules, and \S\ref{sec:method} builds them.

\subsection{Problem Formulation and Configuration Space}
\label{sec:model}

\noindent\textbf{Problem formulation: the layer-output reconstruction objective.} CHALICE optimizes the dequantized weight $\widehat W$ of a linear layer $W\in\mathbb{R}^{m\times n}$ under the artifact's rules, so fixing $\widehat W$ fixes codes, stored scales and global multiplier together. Error is measured on the layer \emph{output}: a frozen objective adapter supplies the deployment-time input $X_c\in\mathbb{R}^{n\times T}$ ($T$ tokens) and reference output $Y_{\mathrm{ref}}\in\mathbb{R}^{m\times T}$. The objective is the same in every case:
\begin{equation}
F(\widehat W;X_c,Y_{\mathrm{ref}})=\lVert \widehat W X_c-Y_{\mathrm{ref}}\rVert_F^2 .
\tag{1}\label{eq:1}
\end{equation}

All token dependence of Eq.~\eqref{eq:1} passes through three sufficient matrices:
\begin{equation}
H_{\mathrm{raw}}=X_cX_c^\top,
\qquad
R_{\mathrm{raw}}=Y_{\mathrm{ref}}X_c^\top,
\qquad
c_{\mathrm{ref}}=\lVert Y_{\mathrm{ref}}\rVert_F^2,
\tag{2}\label{eq:2}
\end{equation}
so Eq.~\eqref{eq:1} reduces to $F(\widehat W)=\operatorname{tr}(\widehat W H_{\mathrm{raw}}\widehat W^\top)-2\langle R_{\mathrm{raw}},\widehat W\rangle_F+c_{\mathrm{ref}}$. Every token enters only through these three matrices, and the solver never touches $X_c$ or $Y_{\mathrm{ref}}$ again.

\noindent\textbf{Deployable configuration space.} Only artifact-writable values are optimized, over the $K$ scale-sharing regions of a layer: $\widehat W(Q,s)=\sum_{g=1}^{K}s_g\bar Q_g$ (MXFP4, $s\in\mathcal S_{\mathrm{E8M0}}^K$) and $\widehat W(\alpha,\delta,Q)=\alpha\sum_{g=1}^{K}\delta_g\bar Q_g$ (NVFP4, $\delta\in\mathcal S_{\mathrm{E4M3}}^K$, $\alpha\in\mathcal A_{\mathrm{art}}$), with $Q\in\mathcal C_{\mathrm{E2M1}}^{m\times n}$ the code matrix over the E2M1 (FP4) alphabet and hardware-fixed masks $\bar Q_g=M_g\odot Q$. The masks carry the layout, so the same code matrix under a different tile is a different configuration. Here $\mathcal A_{\mathrm{art}}\subset\mathbb R_{>0}$ is the finite set of FP32 multipliers the runtime accepts, and $\mathcal S_{\mathrm{E8M0}},\mathcal S_{\mathrm{E4M3}}$ are the positive scale alphabets of the two formats (symbols: Appendix~\ref{app:notation}).

With $Q$ fixed, $F$ is a quadratic form in the scales, $F(Q,s)=s^\top P(Q)s-2b(Q)^\top s+c_{\mathrm{ref}}$:
\begin{equation}
P(Q)_{gh}=\langle \bar Q_gX_c,\bar Q_hX_c\rangle_F,
\qquad
b(Q)_g=\langle Y_{\mathrm{ref}},\bar Q_gX_c\rangle_F=\langle R_{\mathrm{raw}},\bar Q_g\rangle_F .
\tag{3}\label{eq:3}
\end{equation}
Since $P(Q)\succeq0$ the relaxation is convex, and $P(Q)_{gh}\neq0$ marks coupled regions (Appendix~\ref{app:C1}). With the layout fixed, only the code matrix and the $K$ stored scales vary, and the feasible set is finite. The two formats lead to one target problem, with $\sigma^{(\mathrm f)}$ the scale parameters of format $\mathrm f\in\{\mathrm{MX},\mathrm{NV}\}$ and $F$ standing for $F(Q,s)$ (MXFP4) or $F(\alpha,\delta,Q)$ (NVFP4):
\begin{equation}
\min_{Q,\,\sigma^{(\mathrm f)}}\;F\quad\text{s.t.}\quad Q\in\mathcal C_{\mathrm{E2M1}}^{m\times n},\ \ \sigma^{(\mathrm{MX})}=s\in\mathcal S_{\mathrm{E8M0}}^K,\ \ \sigma^{(\mathrm{NV})}=(\alpha,\delta)\in\mathcal A_{\mathrm{art}}\times\mathcal S_{\mathrm{E4M3}}^K.
\tag{4}\label{eq:4}
\end{equation}
The runtime stores $\alpha$ and $\delta$ as separate fields that never merge, so the global multiplier is re-derived at every commit rather than searched (\S\ref{sec:m1}). Only complete deployable configurations are optimized. Continuous scales, STE parameters, GPTQ residuals and beam logits enter only as proposals. 

\subsection{Motivation}
\label{sec:motiv}

\begin{wrapfigure}[12]{r}{0.4\linewidth}
\vspace{-1pt}
\centering
\includegraphics[width=0.92\linewidth]{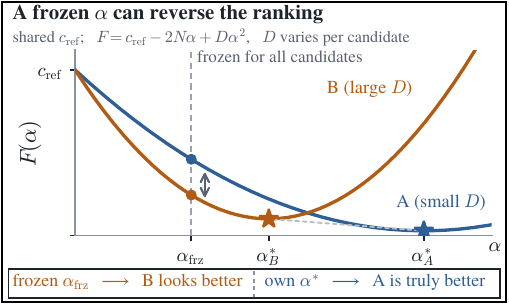}
\captionsetup{singlelinecheck=false,font=small}
\captionof{figure}{\textbf{Frozen $\alpha$ flips the ranking.} Region $B$ wins at a frozen $\alpha_{\mathrm{frz}}$, region $A$ at its own $\alpha^*$.}
\label{fig:obs1}
\end{wrapfigure}

Two neighbouring regions can cancel each other. Let region $A$ contribute error $+u$ and region $B$ error $-u$: each is wrong on its own, yet $F=\lVert u\rVert^2+\lVert u\rVert^2-2\lVert u\rVert^2=0$ and the layer output is exact. A per-region criterion sees only its own $\lVert u\rVert^2$ and drives it toward zero, so each region leaves the cancelling pair for its own best legal value; the cross term that absorbed both errors is gone and the layer error becomes the residual. Neither region did anything wrong: the layer objective is not the sum of two region objectives, and no approximation is involved. The next two observations test two simplifications of that score---a frozen global multiplier and one-region-at-a-time scoring---and the distance from the block-wise optimum.

\noindent\textbf{Observation 1: the conditionally optimal $\alpha$ is a function of the candidate, not an input to the solve.} With $(Q,\delta)$ fixed, the objective in $\alpha$ is the upward-opening quadratic $F=c_{\mathrm{ref}}-2N\alpha+D\alpha^{2}$ ($D=0$: Lemma~\ref{lem:1}). The coefficient $D$ is the candidate's own output energy and changes from candidate to candidate, while $\alpha^*$ follows from $(N,D)$ alone (Eq.~\eqref{eq:5}). A frozen $\alpha_{\mathrm{frz}}$ therefore costs $D(\alpha_{\mathrm{frz}}-\alpha^*)^{2}$ ($N\ge0$, more for $N<0$, Appendix~\ref{app:C2}), and two candidates far apart in $\alpha^*$ can swap places (Figure~\ref{fig:obs1}). The single-layer objective $\Phi$ (Appendix~\ref{app:C6}) is essentially unchanged by the frozen multiplier (0.094\% either way), while re-deriving it moves the cumulative loss in Table~\ref{tab:ablation} from 3.43 to 3.47. The damage is to the ordering of candidates, not to one layer's $\Phi$.

\begin{figure}[t]
\centering
\includegraphics[width=\linewidth]{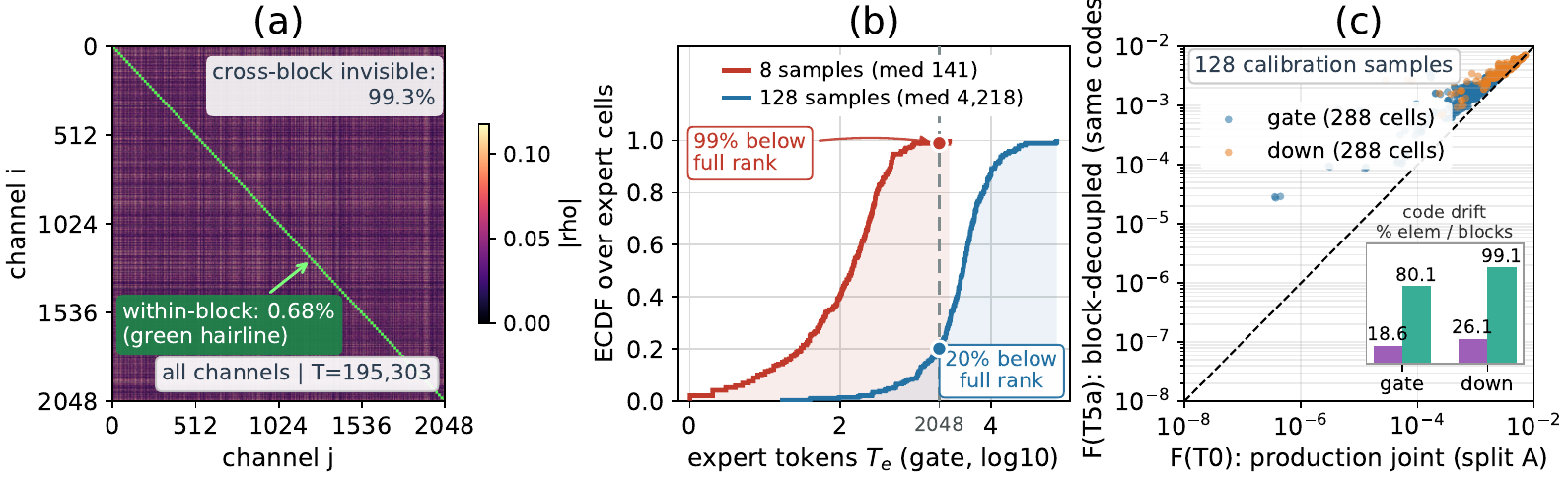}
\caption{\textbf{Block-diagonal assumptions vs.\ the real coupling.} $C$: normalized Hessian, $C_{ij}=H_{ij}/\sqrt{H_{ii}H_{jj}}$ ($H=H_{\mathrm{raw}}$). \textbf{(a)}~Off-diagonal energy is cross-region. \textbf{(b)}~Gate cells below full rank. \textbf{(c)}~Block-decoupled proxy vs.\ production; inset: code drift.}
\label{fig:1}
\end{figure}

\noindent\textbf{Observation 2: the gap is in the criterion, and neither codes nor scales are final.} Table~\ref{tab:obs} puts the per-region solution back into the layer loss: $1.71$--$2.60\times$ worse on attention and $4.69$--$11.92\times$ worse on the routed path. Panel (a) locates the missing term (Figure~\ref{fig:1}): block decoupling sees only the main-diagonal blocks of the diagonally normalized Hessian $C$, which hold \textbf{0.68\%} of the off-diagonal energy; cross-region entries hold the other \textbf{99.32\%}. The gap is not a shortage of search: against the block-decoupled \emph{exhaustive-optimal} baseline, 494 of 576 comparable cells are worse (panel (c)), and the same proxy \emph{improves} by $2.1\%$ on a synthetic block-diagonal $H_{\mathrm{raw}}$. Legalization does not finalize the codes either: error feedback rewrites 26.1\% of them, and revisiting codes and scales afterwards (Table~\ref{tab:coupling-b}) keeps the layer error down.

Three requirements follow. The first observation gives one: each candidate needs its own closed-form optimal global scale (\S\ref{sec:m1}). The second gives the other two: scoring has to keep the full coupling at a cost quadratic in the move support rather than in the layer (\S\ref{sec:m2}), and codes and scales have to be revisited together under an auditable bound (\S\ref{sec:m3}). Within-block scoring~\citep{ref1,ref2,ref15,ref16} sees 0.7\% of the coupling energy. \S\ref{sec:method} is built to meet all three.

\section{Method}
\label{sec:method}

Figure~\ref{fig:overview} gives the shape of the method: what is searched, why exact scoring is affordable, and what one round does. The three panels are \S\ref{sec:m1}, \S\ref{sec:m2} and \S\ref{sec:m3}.

\subsection{Profiling the Deployable Global Multiplier}
\label{sec:m1}

Fixing $(Q,\delta)$, let $N=b(Q)^\top\delta$ and $D=\delta^\top P(Q)\delta$; the layer objective then reduces to a scalar quadratic in $\alpha$, $F(\alpha,\delta,Q)=c_{\mathrm{ref}}-2N\alpha+D\alpha^2$. For $D>0$ the conditional optimum in the continuous domain is
\begin{equation}
\alpha^*(\delta,Q)=\frac{[N]_+}{D},
\qquad [x]_+=\max(x,0),
\tag{5}\label{eq:5}
\end{equation}
Substituting $\alpha^*$ gives the profiled relaxation $F^*(\delta,Q)=c_{\mathrm{ref}}-[N]_+^2/D$ of Eq.~\eqref{eq:C1.2}, used in proposals and in the lower bound of Lemma~\ref{lem:3} (Appendix~\ref{app:C6}). What the method compares is the \emph{deployable} multiplier:
\begin{equation}
\alpha^*_{\mathrm{art}}(\delta,Q)\in\arg\min_{\alpha\in\mathcal A_{\mathrm{art}}}\big(c_{\mathrm{ref}}-2N\alpha+D\alpha^2\big).
\tag{6}\label{eq:6}
\end{equation}

\afterpage{%
\begin{figure}[t]
\centering
\includegraphics[width=\linewidth]{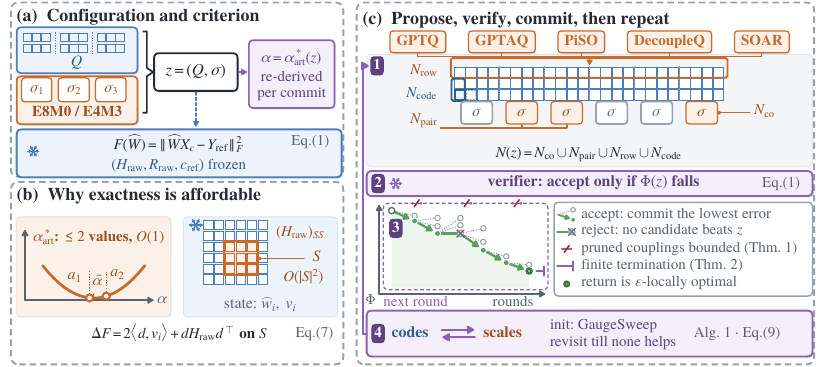}
\caption{\textbf{CHALICE at a glance.} \textbf{(a)}~Searched configuration $z$ (codes $Q$, scales $\sigma$); multiplier re-derived per commit. \textbf{(b)}~$\alpha^*_{\mathrm{art}}$ closed-form; $\Delta F$ exact on support $S$ (Eq.~\eqref{eq:7}). \textbf{(c)}~Proposals scored by one frozen verifier, accepted only when $\Phi$ falls (Eq.~\eqref{eq:1}).}
\label{fig:overview}
\end{figure}%
}

\begin{lemma}[Conditionally optimal global multiplier]
\label{lem:1}
Fix $(Q,\delta)$. If $D>0$, the unique minimizer of $F$ over $\alpha\ge0$ is the stationary point $\bar\alpha=N/D$ for $N>0$, and the boundary $\alpha=0$ for $N\le0$. If $D=0$ then $N=0$ and $F$ is identically $c_{\mathrm{ref}}$ for every $\alpha$, so all legal multipliers tie and any of them can be stored; we set $F^*:=c_{\mathrm{ref}}$ (the $D=0$ branch is proved in Appendix~\ref{app:C2}).
\end{lemma}

\begin{corollary}[The deployable solution compares at most two candidates]
\label{cor:1}
Let $D>0$ and $\bar\alpha=N/D$. If $\bar\alpha>0$, a minimizer of Eq.~\eqref{eq:6} is one of the two $\mathcal A_{\mathrm{art}}$ values bracketing $\bar\alpha$, or the nearest legal value when $\bar\alpha$ lies outside the stored range. If $\bar\alpha\le0$, it is $\min\mathcal A_{\mathrm{art}}$. Proof in Appendix~\ref{app:C2}.
\end{corollary}

Corollary~\ref{cor:1} reduces the multiplier difficulty to a comparison of at most two adjacent deployable values. The multiplier is restricted to the deployable $\mathcal A_{\mathrm{art}}$, unlike the joint scaled-codebook solution of \citep{ref10}, and both boundary cases occur under asymmetric targets. Each candidate is scored under its own conditionally optimal deployable multiplier.

\subsection{Exact Incremental Verification over the Move Support}
\label{sec:m2}

For the $i$-th output row, let $\widehat w_i$ be the current dequantized weight row and $r_i$ the corresponding row of $R_{\mathrm{raw}}$, and maintain the half-gradient $v_i=\widehat w_iH_{\mathrm{raw}}-r_i$. If a legal candidate changes this row by $d\in\mathbb R^{1\times n}$, then
\begin{equation}
\Delta F=2\langle d,v_i\rangle+dH_{\mathrm{raw}}d^\top .
\tag{7}\label{eq:7}
\end{equation}
If $d$ is supported only on an input index set $S$, both terms use only $(v_i)_S$ and $(H_{\mathrm{raw}})_{SS}$, so every off-diagonal entry among the changed positions survives and the scoring cost is $O(\lvert S\rvert^{2})$. Acceptance updates $\widehat w_i\leftarrow\widehat w_i+d$ and $v_i\leftarrow v_i+dH_{\mathrm{raw}}$. In \emph{exact arithmetic} Eq.~\eqref{eq:7} equals direct recomputation of Eq.~\eqref{eq:1}. Floating point drifts the state, and Theorems~\ref{thm:2}--\ref{thm:3} need a consistently evaluated $\Phi$, so acceptance uses the recomputed $\Phi$ (\texttt{Phi(z\_best)}, Appendix~\ref{app:algo}) or a periodic refresh. A 2D scale tile sums over the affected rows. Proposals may keep a damped $H_{\mathrm{prop}}=H_{\mathrm{raw}}+\lambda I$; the verifier always uses $(H_{\mathrm{raw}},R_{\mathrm{raw}},c_{\mathrm{ref}})$ under one normalization.

\noindent\textbf{Profiled incremental scoring (\S\ref{sec:m1}).} Let $V=\sum_g\delta_g\bar Q_g$ be the dequantized weight without the global factor, $N=\langle R_{\mathrm{raw}},V\rangle_F$, $D=\langle VH_{\mathrm{raw}},V\rangle_F$; a local change to $V$ updates $(N,D)$ incrementally (Eq.~\eqref{eq:C3.1}), and the adjacent deployable values are then compared by Eq.~\eqref{eq:6}. Every local candidate is scored under a re-optimized legal global field without a round of $\alpha$ updates, which is what turns the multiplier difficulty into an $O(1)$ increment. Global fields shared across tensors accumulate $(N,D,c_{\mathrm{ref}})$ over their scope (derivation in Appendix~\ref{app:C3}).

\noindent\textbf{Exact conditional-optimal rule for a code coordinate.} The same incremental state yields the exact conditionally optimal solution for a single code coordinate. Let $g(j)$ index the region of column $j$, with effective scale $\sigma_j$ ($s_{g(j)}$ for MXFP4, $\alpha\delta_{g(j)}$ for NVFP4), i.e., $\widehat w_{ij}=\sigma_jq_{ij}$, $q_{ij}\in\mathcal C_{\mathrm{E2M1}}$. With the rest of row $i$ fixed, the exact conditionally optimal $q_{ij}$ under the frozen objective is
\begin{equation}
q^*_{ij}=\Pi_{\mathcal C}\!\Big(q_{ij}-\frac{v_{ij}}{\sigma_j\,(H_{\mathrm{raw}})_{jj}}\Big),
\tag{8}\label{eq:8}
\end{equation}
where $\Pi_{\mathcal C}$ is nearest rounding onto $\mathcal C_{\mathrm{E2M1}}$ (saturating out of range). Each coordinate costs $O(1)$ and adds no state, because it reuses the $v_i$ that the verifier already maintains. The code side of the neighborhood $\mathcal N(z)$ is then fully specified, and the certificate of Theorem~\ref{thm:3} covers both sides. The completing-the-square derivation, boundary cases such as $(H_{\mathrm{raw}})_{jj}=0$, and the difference from GPTQ's column-wise rule are in Appendix~\ref{app:C3}.

\needspace{14\baselineskip}
\subsection{Coupled Native-Format Sweep}
\label{sec:m3}

The full $P$ is dense over many regions and the joint labels cannot be enumerated. CHALICE keeps a sparse $\widetilde P$ with three kinds of edge: strong normalized couplings, edges that could flip a decision under the current residual, and edges responsible for single-move barriers. Each edge moves with its transpose and $\widetilde P_{gg}=P_{gg}$. The solve is an anytime loop over $z$, the legal values of the $K$ regions ($(Q,s)$ for MXFP4, $(Q,\delta)$ for NVFP4), with the deployment parameters given by $\alpha^*_{\mathrm{art}}(z)$ of Eq.~\eqref{eq:6}. Each round proposes from the cheapest class and accepts by $\Phi(z)$ recomputed from Eq.~\eqref{eq:1}. One round sweeps the neighborhood
\begin{equation}
\mathcal N(z)=\mathcal N_{\mathrm{co}}(z)\;\cup\;\mathcal N_{\mathrm{pair}}(z)\;\cup\;\mathcal N_{\mathrm{row}}(z)\;\cup\;\mathcal N_{\mathrm{code}}(z),
\tag{9}\label{eq:9}
\end{equation}
namely the single-region proposal band ($\mathcal N_{\mathrm{co}}$; the stored scale moved up to $r$ steps, $r{=}1$ in production, along the E4M3 / E8M0 positive tables), the scales at both ends of a retained edge ($\mathcal N_{\mathrm{pair}}$), the whole-row joint move of the intra-row Jacobi below ($\mathcal N_{\mathrm{row}}(z)$), and single code coordinates at their conditionally optimal value (Eq.~\eqref{eq:8}). Every commit re-solves $\alpha$, so no move follows the global multiplier direction. Initialization uses fixed-code \textbf{GaugeSweep}, which takes the minimum-norm direction $u=P(Q)^+b(Q)$ ($P(Q)^+$: Moore--Penrose pseudoinverse) and keeps candidates only at rounding breakpoints (Appendix~\ref{app:C4}). The pruned part $E=P-\widetilde P$ is covered by the computable bound of Theorem~\ref{thm:1} (Appendix~\ref{app:C5}), $\varepsilon\ge0$ is the acceptance tolerance, and definitions and proofs are in Appendices~\ref{app:C5}--\ref{app:C6}.

The code stage changes $Q$, hence $P(Q)$ and $b(Q)$; the scale stage changes $\sigma$, hence the conditionally optimal code of Eq.~\eqref{eq:8}. Each stage invalidates the conditional optimum of the other, so the round count is a budget parameter (procedure and termination in Algorithm~\ref{alg:1}, Appendix~\ref{app:algo}).

\noindent\textbf{Intra-row proposals, whole-row adjudication.} Sequential per-region execution would recompute row statistics after every region moves, at one commit per region ($K_{\mathrm{row}}=n/\bar B$). CHALICE batches by \emph{one output row} (\textbf{intra-row Jacobi}): from the pre-move row statistics $\widehat v_i$ (row $i$ of $V$) every region proposes on $(H_{\mathrm{raw}})_{gg}$, the lowest profiled value is taken per region, and the proposals combine into a whole-row move $d^{\mathrm{row}}$. Once $\alpha$ is re-solved, the row is re-checked by Eq.~\eqref{eq:C3.2} and accepted or discarded as a unit, with rows still moving one at a time. Preparation cost then does not depend on the proposal count (Appendix~\ref{app:complexity}), and a whole-row commit is adjudicated by the same criterion as direct recomputation of Eq.~\eqref{eq:1}.

\section{Evaluations}
\label{sec:exp}

The experiments turn the single-cell measurements of \S\ref{sec:motiv} into cross-model and cross-layer statistics, and test each module of \S\ref{sec:method} on its own. Every run follows the protocol below.

\subsection{Settings}
\label{sec:exp-protocol}

\begin{itemize}[itemsep=1pt,parsep=0pt,topsep=3pt]
\item \textbf{Models:} Llama-3.1-8B (Dense/Llama)~\citep{llama3}, Qwen3.5-9B (Dense/Qwen) and Qwen3.5-35B-A3B (MoE/Qwen, the model of Figure~\ref{fig:1})~\citep{qwen35}, and Qwen3.8 Flash-Next-125B~\citep{qwen38}.
\item \textbf{Calibration:} WikiText-2 train~\citep{wikitext}, with $T\in\{1024,2048,4096\}$ in three tiers; symmetric uses the FP input and asymmetric uses $X_{\mathrm{quant}}$ from quantized predecessors. Evaluation and calibration token intervals do not overlap.
\item \textbf{Baselines:} GPTQ~\citep{ref11} (ICLR 2023), SOAR~\citep{ref3} (NVFP4 joint scale optimization with deployed scale separation), and a legal RTN artifact with one profiled frozen multiplier. A baseline ported to FP4 microscaling keeps its own search procedure and objective; only the verifier is replaced by Eq.~\eqref{eq:1}.
\item \textbf{Metrics.} PPL = WikiText-2 perplexity ($\downarrow$); ARC-C/ARC-E~\citep{arc} and PIQA~\citep{piqa} are zero-shot accuracies ($\uparrow$); HS = HellaSwag~\citep{hellaswag}; MMLU~\citep{mmlu} is 5-shot log-likelihood ($\uparrow$); AIME = AIME25~\citep{aime25} (avg@64); GPQA = GPQA-Diamond~\citep{gpqa} (avg@10); Avg = mean of the reported accuracy columns (ARC-C through GPQA); Q = Qwen, FN = Flash-Next, L = Llama, and the BF16 reference is listed once per model. Avg is a per-block mean---seven accuracy columns for Qwen, five for Llama-3.1-8B, four for Llama-3.1-70B.

\end{itemize}

Table~\ref{tab:ablation} cumulates three ablation stages from RTN: \emph{ScaleSolve} (the legal RTN artifact---one profiled, frozen multiplier---upgraded with the closed-form per-region scale solve of App.~\ref{app:C4}), \emph{GMP} (the analytic multiplier profile of \S\ref{sec:m1}, the closed form replacing the frozen multiplier), and \emph{EIV} (the exact incremental verifier of \S\ref{sec:m2}, shipped together with the coupled native-format sweep \emph{CNS} of \S\ref{sec:m3}).

\subsection{End-to-End Main Tables}
\label{sec:exp-e3}

\begin{table}[t]
\centering
\caption{\textbf{Qwen models.} NVFP4 (NV) and MXFP4 (MX) blocks; best per block in bold.}\label{tab:qwen}
\small
\setlength{\tabcolsep}{1.6pt}
\renewcommand{\arraystretch}{1.0}
\begin{tabularx}{\linewidth}{>{\raggedright\arraybackslash}p{0.92in} >{\raggedright\arraybackslash}p{0.32in} >{\raggedright\arraybackslash}p{0.62in} Y Y Y Y Y Y Y Y Y}
\toprule
Model & Fmt & Method & {\scriptsize PPL} & {\scriptsize ARC-C} & {\scriptsize ARC-E} & {\scriptsize HS} & {\scriptsize PIQA} & {\scriptsize MMLU} & {\scriptsize AIME} & {\scriptsize GPQA} & {\scriptsize Avg} \\
\midrule
\multirow{9}{=}{Q3.5-9B} & \multirow{5}{*}{NV} & BF16 & 7.93 & 55.71 & 74.20 & 78.03 & 80.03 & 69.97 & 73.80 & 78.64 & 72.91 \\
\noalign{\vskip 2pt\hbox to \hsize{\leaders\hbox{\rule{2pt}{0.4pt}\hspace{1.5pt}}\hfill}\vskip 2pt}
 & & RTN & 8.40 & 55.97 & 75.71 & 76.69 & 79.32 & 69.81 & 58.80 & 73.64 & 69.99 \\
 & & SOAR & 8.31 & 53.83 & 72.60 & \textbf{76.95} & 79.76 & 68.71 & 58.54 & 73.94 & 69.19 \\
 & & GPTQ & \textbf{8.30} & 55.37 & \textbf{77.39} & 76.40 & \textbf{80.30} & \textbf{73.45} & 57.40 & 72.47 & 70.40 \\
 & & \cellcolor{blue!10}\textbf{CHALICE} & \cellcolor{blue!10}8.39 & \cellcolor{blue!10}\textbf{56.48} & \cellcolor{blue!10}76.09 & \cellcolor{blue!10}76.50 & \cellcolor{blue!10}80.25 & \cellcolor{blue!10}70.21 & \cellcolor{blue!10}\textbf{61.35} & \cellcolor{blue!10}\textbf{75.86} & \cellcolor{blue!10}\textbf{70.96} \\
\cmidrule(lr){2-12}
 & \multirow{4}{*}{MX} & RTN & 9.13 & 52.55 & 74.32 & 74.05 & 78.40 & 65.06 & 26.30 & 62.67 & 61.91 \\
 & & SOAR & 9.19 & 54.09 & 75.08 & 74.56 & 78.29 & 65.09 & \textbf{28.22} & 65.55 & 62.98 \\
 & & GPTQ & 9.11 & 52.98 & 74.83 & \textbf{74.79} & 78.67 & \textbf{75.32} & 26.25 & \textbf{67.77} & 64.37 \\
 & & \cellcolor{blue!10}\textbf{CHALICE} & \cellcolor{blue!10}\textbf{9.06} & \cellcolor{blue!10}\textbf{54.77} & \cellcolor{blue!10}\textbf{75.96} & \cellcolor{blue!10}74.64 & \cellcolor{blue!10}\textbf{78.78} & \cellcolor{blue!10}75.09 & \cellcolor{blue!10}27.81 & \cellcolor{blue!10}67.47 & \cellcolor{blue!10}\textbf{64.93} \\
\midrule
\multirow{9}{=}{Q3.5-35B-A3B} & \multirow{5}{*}{NV} & BF16 & 6.48 & 62.03 & 79.37 & 82.56 & 83.24 & 84.86 & 85.68 & 83.03 & 80.11 \\
\noalign{\vskip 2pt\hbox to \hsize{\leaders\hbox{\rule{2pt}{0.4pt}\hspace{1.5pt}}\hfill}\vskip 2pt}
 & & RTN & \textbf{6.78} & 58.53 & 78.74 & \textbf{81.21} & \textbf{82.48} & 83.30 & \textbf{80.10} & \textbf{81.52} & \textbf{77.98} \\
 & & SOAR & 6.86 & 58.95 & \textbf{79.58} & 81.05 & 82.31 & \textbf{83.54} & 79.43 & 80.91 & 77.97 \\
 & & GPTQ & 6.86 & 59.47 & 78.32 & 81.16 & 81.88 & 83.42 & 78.28 & 80.15 & 77.53 \\
 & & \cellcolor{blue!10}\textbf{CHALICE} & \cellcolor{blue!10}6.86 & \cellcolor{blue!10}\textbf{59.72} & \cellcolor{blue!10}78.57 & \cellcolor{blue!10}80.88 & \cellcolor{blue!10}82.04 & \cellcolor{blue!10}83.32 & \cellcolor{blue!10}78.28 & \cellcolor{blue!10}80.56 & \cellcolor{blue!10}77.62 \\
\cmidrule(lr){2-12}
 & \multirow{4}{*}{MX} & RTN & 7.44 & 58.10 & 77.94 & 79.56 & 80.95 & 82.65 & 67.65 & 79.59 & 75.21 \\
 & & SOAR & 7.46 & \textbf{60.66} & \textbf{79.37} & 79.79 & \textbf{81.12} & \textbf{82.71} & 67.29 & \textbf{80.30} & \textbf{75.89} \\
 & & GPTQ & \textbf{7.36} & 58.53 & 79.29 & 79.80 & 80.90 & 82.25 & \textbf{69.32} & 80.10 & 75.74 \\
 & & \cellcolor{blue!10}\textbf{CHALICE} & \cellcolor{blue!10}7.37 & \cellcolor{blue!10}59.13 & \cellcolor{blue!10}79.16 & \cellcolor{blue!10}\textbf{80.30} & \cellcolor{blue!10}81.01 & \cellcolor{blue!10}82.30 & \cellcolor{blue!10}65.78 & \cellcolor{blue!10}78.98 & \cellcolor{blue!10}75.24 \\
\midrule
\multirow{9}{=}{Q3.8-FN-125B} & \multirow{5}{*}{NV} & BF16 & 4.50 & 63.56 & 79.29 & 87.54 & 83.84 & 87.08 & 88.23 & 87.47 & 82.43 \\
\noalign{\vskip 2pt\hbox to \hsize{\leaders\hbox{\rule{2pt}{0.4pt}\hspace{1.5pt}}\hfill}\vskip 2pt}
 & & RTN & 5.02 & \textbf{62.20} & 77.48 & 85.69 & \textbf{82.53} & 82.17 & 82.65 & 83.23 & 79.42 \\
 & & SOAR & 4.92 & 61.26 & \textbf{78.15} & 86.04 & 82.42 & 83.86 & 84.21 & 83.88 & 79.97 \\
 & & GPTQ & 4.84 & 62.03 & 77.18 & 86.07 & 81.82 & 83.47 & 84.32 & \textbf{86.51} & \textbf{80.20} \\
 & & \cellcolor{blue!10}\textbf{CHALICE} & \cellcolor{blue!10}\textbf{4.83} & \cellcolor{blue!10}60.06 & \cellcolor{blue!10}75.25 & \cellcolor{blue!10}\textbf{86.23} & \cellcolor{blue!10}82.42 & \cellcolor{blue!10}\textbf{84.11} & \cellcolor{blue!10}\textbf{85.57} & \cellcolor{blue!10}85.25 & \cellcolor{blue!10}79.84 \\
\cmidrule(lr){2-12}
 & \multirow{4}{*}{MX} & RTN & 5.65 & \textbf{61.94} & \textbf{80.30} & 84.94 & \textbf{82.10} & 80.62 & 78.28 & 85.90 & 79.15 \\
 & & SOAR & 5.51 & 61.09 & 79.54 & 85.30 & 81.77 & 81.33 & 81.61 & 85.15 & 79.40 \\
 & & GPTQ & \textbf{5.20} & \textbf{61.94} & 78.36 & \textbf{86.08} & 81.93 & 81.14 & 91.97 & \textbf{90.45} & \textbf{81.70} \\
 & & \cellcolor{blue!10}\textbf{CHALICE} & \cellcolor{blue!10}5.22 & \cellcolor{blue!10}60.75 & \cellcolor{blue!10}78.57 & \cellcolor{blue!10}86.04 & \cellcolor{blue!10}82.04 & \cellcolor{blue!10}\textbf{81.86} & \cellcolor{blue!10}\textbf{92.86} & \cellcolor{blue!10}89.34 & \cellcolor{blue!10}81.64 \\
\bottomrule
\end{tabularx}
\end{table}

\begin{table}[t]
\centering
\caption{\textbf{Llama-3.1 models.} Left block: 8B; right block: 70B. Metrics as in Table~\ref{tab:qwen}; 8B Avg over five accuracy columns, 70B Avg over its four zero-shot columns.}\label{tab:llama}
\small
\setlength{\tabcolsep}{0.8pt}
\renewcommand{\arraystretch}{1.0}
\begin{tabularx}{\linewidth}{>{\raggedright\arraybackslash}p{0.26in} >{\raggedright\arraybackslash}p{0.62in} Y Y Y Y Y Y Y @{\hspace{5pt}} Y Y Y Y Y Y Y}
\toprule
\multicolumn{2}{c}{} & \multicolumn{7}{c}{\textbf{Llama-3.1-8B}} & \multicolumn{7}{c}{\textbf{Llama-3.1-70B}} \\
\cmidrule(lr){3-9}\cmidrule(lr){10-16}
Fmt & Method & {\scriptsize PPL} & {\scriptsize ARC-C} & {\scriptsize ARC-E} & {\scriptsize HS} & {\scriptsize PIQA} & {\scriptsize MMLU} & {\scriptsize Avg} & {\scriptsize PPL} & {\scriptsize ARC-C} & {\scriptsize ARC-E} & {\scriptsize HS} & {\scriptsize PIQA} & {\scriptsize MMLU} & {\scriptsize Avg} \\
\midrule
\multirow{5}{*}{NV} & BF16 & 7.11 & 55.03 & 79.75 & 79.27 & 80.90 & 68.28 & 72.65 & 3.71 & 63.22 & 83.75 & 84.64 & 83.73 & 82.11 & 78.84 \\
\noalign{\vskip 2pt\hbox to \hsize{\leaders\hbox{\rule{2pt}{0.4pt}\hspace{1.5pt}}\hfill}\vskip 2pt}
 & RTN & 7.78 & 53.24 & 77.35 & \textbf{77.63} & \textbf{79.86} & 65.03 & 70.62 & 4.431 & 62.62 & 83.08 & 83.82 & 83.13 & 80.33 & 78.16 \\
 & SOAR & \textbf{7.71} & 53.58 & \textbf{78.78} & 77.43 & 79.10 & \textbf{65.86} & \textbf{70.95} & \textbf{4.358} & 61.68 & 82.87 & \textbf{84.02} & \textbf{84.27} & \textbf{80.65} & 78.21 \\
 & GPTQ & 7.73 & 51.55 & 77.21 & 76.98 & 79.23 & 64.92 & 69.98 & 4.54 & 62.79 & \textbf{83.54} & 83.72 & 83.29 & 80.56 & 78.34 \\
 & \cellcolor{blue!10}\textbf{CHALICE} & \cellcolor{blue!10}7.76 & \cellcolor{blue!10}\textbf{53.66} & \cellcolor{blue!10}78.15 & \cellcolor{blue!10}76.73 & \cellcolor{blue!10}79.48 & \cellcolor{blue!10}65.14 & \cellcolor{blue!10}70.63 & \cellcolor{blue!10}4.487 & \cellcolor{blue!10}\textbf{63.65} & \cellcolor{blue!10}83.50 & \cellcolor{blue!10}83.80 & \cellcolor{blue!10}83.13 & \cellcolor{blue!10}80.38 & \cellcolor{blue!10}\textbf{78.52} \\
\cmidrule(lr){1-9}\cmidrule(lr){10-16}
\multirow{4}{*}{MX} & RTN & \textbf{8.79} & 50.59 & 74.49 & 75.38 & 77.58 & 60.73 & 67.75 & 7.03 & 61.68 & 83.33 & \textbf{83.03} & 82.15 & 78.33 & 77.55 \\
 & SOAR & \textbf{8.79} & 50.59 & 74.57 & 75.34 & \textbf{79.05} & 60.68 & 68.05 & \textbf{5.128} & 62.20 & \textbf{84.09} & 82.95 & 83.13 & 79.16 & \textbf{78.09} \\
 & GPTQ & 8.84 & \textbf{52.38} & 73.73 & \textbf{75.49} & 77.52 & \textbf{61.49} & 68.12 & 5.36 & 62.11 & 82.57 & 82.84 & 82.75 & 79.37 & 77.57 \\
 & \cellcolor{blue!10}\textbf{CHALICE} & \cellcolor{blue!10}8.80 & \cellcolor{blue!10}50.42 & \cellcolor{blue!10}\textbf{75.71} & \cellcolor{blue!10}75.44 & \cellcolor{blue!10}77.96 & \cellcolor{blue!10}61.33 & \cellcolor{blue!10}\textbf{68.17} & \cellcolor{blue!10}5.376 & \cellcolor{blue!10}\textbf{62.45} & \cellcolor{blue!10}83.37 & \cellcolor{blue!10}82.62 & \cellcolor{blue!10}\textbf{83.40} & \cellcolor{blue!10}\textbf{79.46} & \cellcolor{blue!10}77.96 \\
\bottomrule
\end{tabularx}
\end{table}

\needspace{8\baselineskip}
\noindent\textbf{Main Results.} No single baseline dominates. CHALICE is best on Avg in four of the ten blocks---both Q3.5-9B blocks, Llama-8B/MX by 0.05 and Llama-70B/NV by 0.18---SOAR in three, GPTQ in the two 125B blocks and RTN in Q3.5-35B/NV, and nine of the ten lie within 0.36 Avg of the best baseline; the exception, 0.65 on Q3.5-35B/MX, is the largest deficit in the table. The two formats separate. NVFP4 is the tighter block: the four methods span 0.36--1.77 Avg, the best is 0.50--2.51 below BF16, and CHALICE never trails by more than 0.36 there. MXFP4 is the looser one: the span widens to 0.42--3.02 and the gap to BF16 to 0.73--8.54, and both of CHALICE's largest gains over RTN are there (3.02 on Q3.5-9B/MX, 2.49 on 125B/MX). The format sets the lever: MXFP4 has one E8M0 scale per 32 weights and no global field, so gains come from the scale grid and the codes; NVFP4 adds an FP32 multiplier re-derived per candidate, the step Table~\ref{tab:ablation} prices at $+0.37$. PPL is no guide (its within-block spread averages 0.17 on Qwen and 0.55 on Llama, and the orderings cross), so the accuracy columns carry the comparison: CHALICE takes ARC-C in six blocks, AIME in three and MMLU in three, while the legal do-nothing artifact keeps PIQA in four. What separates the methods is the criterion rather than the search---at most 2.81\% of the off-diagonal Hessian energy is within-region (Table~\ref{tab:obs}) and legalization still rewrites 13.1--26.8\% of the codes---and Table~\ref{tab:ablation} prices the three modules at $+0.40$, $+0.37$ and $+0.73$ Avg, $1.50$ over RTN. Every Avg win is on a dense model and no dense block trails by more than 0.36, whereas both MoE blocks trail, on the routed rows with the weakest held-out coupling (ICC 0.65--0.70); on 125B/NV, where the four methods fit inside 0.78 Avg with the best 2.23 below BF16, the 0.36 deficit is confined to the two ARC columns. What repeats is the ranking, not any single 0.1 inside the protocol's $\pm0.9$-point band (\S\ref{sec:exp-e4}).

\needspace{6\baselineskip}
\subsection{Layer-Level Fidelity}
\label{sec:exp-e1}

\noindent The single-cell conclusions of Figure~\ref{fig:1} are tested against whole-model distributions, and $\Phi$ is tested against held-out data.

\needspace{9\baselineskip}
\setlength{\wrapw}{0.4\linewidth}
\sbox{\tabD}{\scriptsize\setlength{\tabcolsep}{0.5pt}%
\renewcommand{\arraystretch}{0.95}%
\begin{tabular*}{\wrapw}{@{\extracolsep{\fill}}lcccc}
\toprule
 & \multicolumn{2}{c}{Attention} & \multicolumn{2}{c}{Routed} \\
\cmidrule(lr){2-3}\cmidrule(lr){4-5}
Metric & QKV in & out & gate/up & down \\
\midrule
Within-region (\%) & 0.35 & 0.90 & 0.69 & 2.81 \\
Proxy penalty ($\times$) & 1.71 & 2.60 & 11.92 & 4.69 \\
Held-out ICC & 0.85 & 0.86 & 0.70 & 0.65 \\
Rewritten (\%) & 24.5 & 26.6 & 13.1 & 26.8 \\
\bottomrule
\end{tabular*}}%
\begin{wraptable}{r}{\wrapw}
\vspace{\wtabtopA}
\centering
\begin{minipage}{\wrapw}
\setlength{\parindent}{0pt}
\caption{\raggedright\textbf{Whole-model coupling audit by projection family.} Q3.5-35B-A3B (MoE), NVFP4. Metrics in text.}\label{tab:obs}
\usebox{\tabD}
\vspace{\wtabpadA}
\end{minipage}
\end{wraptable}

Table~\ref{tab:obs} audits the MoE model with four metrics, one per projection family. \emph{Within-region share} is the off-diagonal Hessian energy inside a scale-sharing region, all that a per-region criterion sees. \emph{Decoupled-proxy penalty} is the ratio of $F$ for a block-decoupled exhaustive-optimal artifact to $F$ for the production single-round solve under the true Hessian; above one, decoupling degrades. \emph{Held-out ICC} (intraclass correlation) is the agreement of coupling directions between disjoint calibration halves, and \emph{rewritten} is the fraction of codes that error feedback changes after legalization. The within-region share never exceeds 3\%, so the off-diagonal energy is overwhelmingly cross-region (Obs.~2). The penalty exceeds one on every projection, 1.71--2.60$\times$ on attention and 4.69--11.92$\times$ on the routed path, so block decoupling degrades under the true Hessian along both paths. The routed columns carry the weakest held-out agreement (ICC 0.65--0.70 against 0.85--0.86), matching their underdetermined per-expert Gram matrices: gate cells stay below full rank at 2048 tokens in 99\% of the cases (Figure~\ref{fig:1}b), and they are the rows the end-to-end tables protect least well.

\needspace{8\baselineskip}
\subsection{Module Ablations}
\label{sec:exp-e4}

\setlength{\wrapw}{0.4\linewidth}
\sbox{\tabC}{\small\setlength{\tabcolsep}{4pt}%
\begin{tabular*}{\wrapw}{@{\extracolsep{\fill}}lccc}
\toprule
Method & Wiki2$\downarrow$ & Avg.$\uparrow$ & Loss$\downarrow$ \\
\midrule
RTN & 9.283 & 43.23 & 3.82 \\
\;\;+ ScaleSolve & 9.159 & 43.63 & 3.43 \\
\;\;+ GMP & 9.387 & 44.00 & 3.47 \\
\;\;+ EIV & \textbf{8.805} & \textbf{44.73} & \textbf{3.13} \\
\midrule
GPTQ & 9.114 & 43.13 & 3.78 \\
\bottomrule
\end{tabular*}}%
\begin{wraptable}[10]{r}{\wrapw}
\vspace{\wtabtopB}
\centering
\begin{minipage}{\wrapw}
\vspace{-8pt}
\caption{\textbf{Cumulative ablation from RTN.} Qwen3.5-9B, NVFP4; best in bold.}\label{tab:ablation}
\usebox{\tabC}
\vspace{\wtabpadB}
\end{minipage}
\vspace{-10pt}
\end{wraptable}

Table~\ref{tab:ablation} adds one component per row, with rung definitions in \S\ref{sec:exp-protocol}. ScaleSolve keeps the single frozen multiplier; from \emph{GMP} on the gauge grid of Appendix~\ref{app:C4} is in use, and \emph{loss} is measured on the calibration stream the solver reduces (Table~\ref{tab:coupling-b} keeps the held-out variant).

The rungs are complementary rather than additive. \emph{ScaleSolve} runs no search at all---one frozen multiplier and one closed-form solve per region---and already delivers 0.39 of the 0.69 layer-loss reduction (3.82 to 3.13) and 0.40 of the 1.50 Avg. \emph{EIV} turns that fidelity into end-to-end accuracy: a further 0.34 loss and 0.73 Avg, and, with the coupled sweep, the largest Wiki2 step of the ladder (0.58, to 8.805, 0.31 under GPTQ). The division of labour is as designed: the solve supplies fidelity, the verifier the acceptance.

\emph{GMP} isolates the multiplier step and is shipped in combination, not alone. It lifts Avg to 44.00 ($+0.37$) while loss stays at 3.47, within 1.2\% of the previous rung: the step changes one global constant on an artifact that already carries a profiled frozen multiplier, so headroom is small and the effect appears in the accuracy mean instead. The production row, with profile and verifier shipped together, achive the best accuracy around all settings.

\needspace{5\baselineskip}
\sbox{\tabA}{\small\setlength{\tabcolsep}{3pt}%
\begin{tabular*}{\wrapw}{@{\extracolsep{\fill}}ccrrr}
\toprule
$b$ & Grp. & Wiki2$\downarrow$ & Avg.$\uparrow$ & Loss$\downarrow$ \\
\midrule
16 & 1 & 10.1018 & 42.80 & 12.35 \\
32 & 2 & 10.1441 & 42.67 & \textbf{9.97} \\
64 & 4 & 10.1267 & 43.03 & 12.24 \\
128$^{\star}$ & 8 & \textbf{10.0948} & 43.17 & 10.50 \\
256 & 16 & 10.1072 & \textbf{43.43} & 14.14 \\
\bottomrule
\end{tabular*}}%
\begin{wraptable}{r}{\wrapw}
\vspace{\wtabtopp}
\centering
\begin{minipage}{\wrapw}
\vspace{-10pt}
\caption{\textbf{Coupling window $b$ (Qwen3-8B, NVFP4);} best in bold.}\label{tab:coupling-b}
\usebox{\tabA}
\end{minipage}
\vspace{-10pt}
\end{wraptable}

\noindent\textbf{Coupling window.} Table~\ref{tab:coupling-b} sweeps the Hessian block size $b$ used when solving group scales: $b{=}16$ is the native scale-sharing region, larger $b$ couples more regions, \emph{Grp.} counts coupled regions, and $\star$ marks the production value. \emph{Layer loss} is the mean relative squared error between BF16 and quantized block outputs over all 36 layers on $8\times2048$ held-out tokens, each run with its own quantized prefix; a global ratio, it is dominated by high-norm tokens.

The sweep is not monotone: loss bottoms at $b{=}32$ (9.97), Avg peaks at $b{=}256$ (43.43). At $b{=}128$ Wiki2 is best (10.0948), loss and Avg within $0.53$ and $0.26$ points of their optima; without the sweep, verifier and gauge fixed, they read 10.0710 PPL, 42.73 Avg and 13.70\% loss.

\setlength{\wrapw}{0.4\linewidth}
\begin{wraptable}[8]{r}{\wrapw}
\vspace{\wtabtopp}
\centering
\begin{minipage}{\wrapw}
\vspace{-8pt}
\captionsetup{font=small}
\caption{\textbf{Coupled-sweep budget.} W2 PPL, loss and s/layer vs.\ \texttt{max\_sweeps}; $\star$: production ($3$).}\label{tab:sweeps}
\vspace{2pt}
\scriptsize\setlength{\tabcolsep}{2pt}%
\begin{tabular*}{\linewidth}{@{\extracolsep{\fill}}lrrr}
\toprule
Sweeps & PPL & Loss & s/layer \\
\midrule
1 & 10.12 & 15.39\% & 84 \\
2 & 10.12 & 13.53\% & 164 \\
3 $\star$ & 10.09 & 10.50\% & 235 \\
5 & 10.13 & 8.51\% & 417 \\
8 & 10.08 & 7.03\% & 756 \\
\bottomrule
\end{tabular*}
\end{minipage}
\vspace{-10pt}
\end{wraptable}

Table~\ref{tab:sweeps} reports the round budget. Layer loss falls monotonically with the number of sweeps, from 15.39\% at one to 7.03\% at eight, but the gain does not carry over to end-to-end accuracy: WikiText-2 PPL spans only 0.05 across the whole ladder and is not monotone. Since the quantization wall clock grows nearly linearly with the budget (84 to 756\,s per layer), we keep three sweeps as the production setting: 10.50\% layer loss at 235\,s, against 7.03\% at 756\,s for eight.

\subsection{Quantization Cost}
\label{sec:exp-e6}

\setlength{\wrapw}{0.4\linewidth}
\sbox{\tabB}{\scriptsize\setlength{\tabcolsep}{2pt}%
\begin{tabular*}{\wrapw}{@{\extracolsep{\fill}}l l r r r}
\toprule
Model & Method & s/layer & Full & Peak \\
\midrule
\multirow{2}{*}{Q3.5-9B} & GPTQ & 43.8 & 0.39 & 12.17 \\
 & \textbf{CHALICE} & 233 & 2.07 & 13.52 \\
\cmidrule(lr){2-5}
\multirow{2}{*}{Q3.5-35B} & GPTQ & 715 & 7.9 & 4.59 \\
 & \textbf{CHALICE} & 2278 & 25.3 & 4.06 \\
\cmidrule(lr){2-5}
\multirow{2}{*}{Q3.8-125B} & GPTQ & 1701 & 22.7 & 7.15 \\
 & \textbf{CHALICE} & 5798 & 77.3 & 6.16 \\
\bottomrule
\end{tabular*}}%
\begin{wraptable}{r}{\wrapw}
\vspace{\wtabtop}
\centering
\begin{minipage}{\wrapw}
\vspace{-8pt}
\caption{\textbf{One NVFP4 pass} on one H20 (96\,GB).}\label{tab:quant-cost}
\usebox{\tabB}
\end{minipage}
\vspace{-2pt}
\end{wraptable}

Table~\ref{tab:quant-cost} times one quantization pass end to end. We run the production pipeline single-process on one NVIDIA H20 (96\,GB, no tensor parallelism) and record, per model, the per-layer wall clock, the total GPU-hours of the pass, and the peak allocation reached during it.

\noindent\textbf{Time.} The overhead over GPTQ is a per-layer constant of $3.2$--$5.3\times$ that does not grow with model size: a full NVFP4 pass on the 124.8B model costs $77$\,GPU$\cdot$h against $23$ for GPTQ. The ratio is largest on the dense 9B, where wide matrices make a GPTQ pass cheap, and falls to $3.2$--$3.4\times$ on the MoE models. The cost is paid once, offline, and inference is unaffected.

\noindent\textbf{Memory.} Peak memory follows the widest projection rather than the parameter count: the 9B dense model ($n{=}4096$, 12288-wide MLP) is the heaviest cell at 12.2--13.5\,GiB, while the 36B MoE needs 4.1--4.6\,GiB. CHALICE exceeds GPTQ by at most 1.35\,GiB ($+11\%$ at 9B) and uses 0.5--1.0\,GiB less on both MoE models. The machine is Hopper, which has no FP4 tensor cores, so wall clock measures solver cost rather than deployed operator throughput.

\section{Related Work}
\label{sec:related}

\noindent\textbf{Native microscaling formats and legal-scale search.} The MX family is defined in \citep{ref13}. A \emph{scale-sharing region} collects the positions that share one stored scale: 1$\times$32 microblocks in MXFP4, 1$\times$16 in NVFP4, or a 2D tile in a given implementation. Legal-scale search is exact inside one microblock and independent across microblocks in the work above. SOAR~\citep{ref3} comes closest to code/scale alternation: it updates the NVFP4 global and local scales jointly, separates a high-precision controller from the stored legal scale, and scores weight-space MSE under an identity input-side Hessian.

\noindent\textbf{Data-aware PTQ and error compensation.} One line approximates the output error with layer-input statistics and propagates the residual during column-wise quantization~\citep{ref11}. Another alternates discrete codes with a continuous scale or zero-point, with a convergence analysis~\citep{ref7,ref14}. Later work fixes codes and updates the continuous scale through the cross-group Hessian~\citep{ref6}, or turns the piecewise RTN assignment versus continuous scale into a data-aware channel-wise scale solve interleaved with error correction~\citep{ref4}. Under sequential PTQ the current layer's effective input already reflects prior quantization, which motivates asymmetric calibration~\citep{ref22}; the reference output itself can also be refined~\citep{ref23}. Assignment, scale and error compensation interact in all of these, and none constrains the deployed scale to E8M0 / E4M3. CHALICE takes their objectives as given: the sequential-PTQ line decides \emph{what to approximate}~\citep{ref11,ref22,ref23}, and CHALICE decides \emph{how legal native FP4 weight parameters approximate it}.

\noindent\textbf{Gradient-based scale learning and MoE calibration.} FOCUS~\citep{ref5} trains continuous shadow variables behind legal E8M0 / E4M3 scales with STE and end-to-end distillation, which is QAT-style calibration; CHALICE is a discrete PTQ solver with no backpropagation and no optimizer state. For MoE, prior work handles inter-expert sampling imbalance, sparse expert calibration and routing-aware weighting~\citep{ref19,ref20,ref21}. These change how statistics are collected, not what is optimized: with pre-frozen per-expert sufficient statistics $(H_e,R_e,c_e)$ for expert $e$ (the per-expert form of Eq.~\eqref{eq:2}), native legal FP4 optimization keeps the same formulation. GGUF K-quants~\citep{ref17,ref18} pack codes, sub-block metadata and superblock coefficients into one hierarchical artifact, the same picture of low-bit PTQ as a problem over the full deployment parameters.

\section{Conclusion}
\label{sec:conclusion}

Native FP4 puts the scale inside the artifact, so the quantizer chooses among finitely many deployable configurations. CHALICE searches that set under one frozen objective: a closed-form global multiplier per candidate, an exact incremental verifier, a coupled sweep with a computable bound on the dropped edges. At most 2.81\% of the coupling energy is within-region, and decoupled solving costs 1.71--2.60$\times$ on attention and 4.69--11.92$\times$ on the routed path. The end-to-end margin is narrower: PPL is decided within 0.1, and the ablation pays 0.04 PPL for layer loss 15.46$\to$12.35. One pass costs 3.2--5.3$\times$ GPTQ and at most 1.35\,GiB of extra memory.

\bibliographystyle{iclr2026_conference}
\bibliography{chalice}

\appendix

\raggedbottom

\section{Notation and Conventions}
\label{app:notation}

\noindent\textbf{Notation table.} The table lists the core symbols and where each is defined. Symbols used only locally are defined where they appear, and appendix equations are numbered (C.1.1) and so on.

{\small
\begin{longtable}{p{0.19\linewidth} p{0.555\linewidth} p{0.16\linewidth}}
\caption{Core symbols used throughout the paper.}\label{tab:symbols}\\
\toprule
Symbol & Meaning & Defined in \\
\midrule
\endfirsthead

\multicolumn{3}{l}{\small\emph{Table~\thetable, continued from the previous page.}}\\
\toprule
Symbol & Meaning & Defined in \\
\midrule
\endhead

\midrule
\multicolumn{3}{r}{\small\emph{Continued on the next page.}}\\
\endfoot

\bottomrule
\endlastfoot

\multicolumn{3}{l}{\textbf{--- Data, objective, and statistics ---}} \\
$m,n,T$ & Layer dimensions; number of calibration tokens & \S\ref{sec:model} \\
$W,\widehat W$ & Floating-point weights; their dequantized image & \S\ref{sec:model} \\
$X_c,Y_{\mathrm{ref}}$ & Deployment input; reference output & Eq.~\eqref{eq:1} \\
$X_{\mathrm{quant}}$ & Inputs from already-quantized predecessors & \S\ref{sec:exp-protocol} \\
$F$ & Layer-output reconstruction objective & Eq.~\eqref{eq:1} \\
$H_{\mathrm{raw}},R_{\mathrm{raw}},c_{\mathrm{ref}}$ & Sufficient statistics of Eq.~\eqref{eq:2} & Eq.~\eqref{eq:2} \\
$e;H_e,R_e,c_e,T_e$ & MoE expert index; its statistics and token count & App.~\ref{app:C1} \\
\multicolumn{3}{l}{\textbf{--- Quantized configuration ---}} \\
$\mathcal C_{\mathrm{E2M1}}$ & E2M1 code alphabet & \S\ref{sec:model} \\
$\mathcal S_{\mathrm{E8M0}},\mathcal S_{\mathrm{E4M3}}$ & Legal scale alphabets (MX / NV) & \S\ref{sec:model} \\
$\mathcal A_{\mathrm{art}}$ & Admissible global multipliers ($0$ excluded) & \S\ref{sec:model} \\
$\Pi_{\mathcal C},\Pi_{\mathcal S}$ & Legalization: RTN with saturation & Eq.~\eqref{eq:8}, App.~\ref{app:artifact} \\
$K,Q$ & Number of regions; the code matrix & \S\ref{sec:model} \\
$M_g,\bar Q_g$ & Region-$g$ mask; masked codes & \S\ref{sec:model} \\
$s;\delta$ & Stored scales: MX blocks / NV locals & \S\ref{sec:model} \\
$\alpha;\gamma$ & Global multiplier; stored inverse $\gamma=1/\alpha$ & \S\ref{sec:m1}, App.~\ref{app:C2} \\
$z;\Omega$ & A configuration; the feasible set & \S\ref{sec:m3}, App.~\ref{app:C6} \\
\multicolumn{3}{l}{\textbf{--- Quadratic form and multiplier ---}} \\
$P(Q),b(Q)$ & Scale-space coupling matrix and linear term & Eq.~\eqref{eq:3} \\
$P(Q)^+,\ker P$ & Pseudoinverse and null space of $P(Q)$ & App.~\ref{app:C2} \\
$N,D$ & Linear / quadratic coefficients in $\alpha$ & \S\ref{sec:m1} \\
$\alpha^*,\alpha^*_{\mathrm{art}},\bar\alpha$ & Conditional optima of the multiplier & Eq.~\eqref{eq:5}, \eqref{eq:6} \\
$F^*$ & Profiled relaxation ($\alpha^*$ substituted back) & Eq.~\eqref{eq:C1.2} \\
\multicolumn{3}{l}{\textbf{--- Moves, scores, and screening ---}} \\
$V=\sum_g\delta_g\bar Q_g$ & Dequantized weights before $\alpha$ & \S\ref{sec:m2} \\
$i,j,g(j),\sigma_j$ & Indices; region of a column and its effective scale & \S\ref{sec:m2} \\
$x_j,q_{ij}$ & Dequantized weight $\sigma_jq_{ij}$; its E2M1 code & \S\ref{sec:m2} \\
$q^*_{ij}$ & Exact conditionally optimal code & Eq.~\eqref{eq:8} \\
$v_i,r_i;r_s$ & Half-gradient $v_i$; row $r_i$ of $R_{\mathrm{raw}}$; scale-space half-gradient $r_s$ & Eq.~\eqref{eq:7}, \eqref{eq:C5.1} \\
$d;S$ & A candidate move; the move's support & Eq.~\eqref{eq:7} \\
$u=P(Q)^+b(Q)$ & Minimum-norm warm start (GaugeSweep) & \S\ref{sec:m3}, App.~\ref{app:C4} \\
$\widetilde P,E$ & Sparse coupling; omitted part $E=P-\widetilde P$ & \S\ref{sec:m3} \\
$\Delta F;\Delta F_P,\widetilde{\Delta F}$ & Objective increments: exact / sparse & Eq.~\eqref{eq:7}, \eqref{eq:C5.2} \\
$A,d_A;\mathcal D_A$ & Active set; candidate moves submitted & Thm.~\ref{thm:1} \\
$\rho_A$ & Screening bound on $\lVert E_{AA}\rVert_2$ & Thm.~\ref{thm:1} \\
\multicolumn{3}{l}{\textbf{--- Guarantees and complexity ---}} \\
$\Phi(z),\Phi_{\min}$ & Profiled hard objective; its minimum & App.~\ref{app:C6} \\
$\mathcal N(z)$ & Neighborhood of Theorem~\ref{thm:3} & Eq.~\eqref{eq:9} \\
$\mathcal V_{ig},r$ & Legal proposal band; its radius & Eq.~\eqref{eq:9} \\
$K_{\mathrm{row}},B,k,L$ & Regions/row, move width, kept edges, candidates & App.~\ref{app:complexity} \\
\end{longtable}
}

\noindent\textbf{Notation conventions.} A few names carry more than one meaning, and the dimension of the argument separates them. (i) $d$ is a weight-space vector in $\mathbb R^{1\times n}$ in Eq.~\eqref{eq:7} and Eq.~\eqref{eq:C3.1}, and a scale-space vector in $\mathbb R^{K}$ in Appendix~\ref{app:C5}. (ii) $r_i$ is the $i$-th output row of $R_{\mathrm{raw}}$, $r_s$ is the scale-space half-gradient, and the subscript-free $r$ is the radius of the legal proposal band. (iii) $B$ is the input width of a move; $b(Q)$ is the linear term of the scale-space quadratic. (iv) A lone $c$ (Eq.~\eqref{eq:C4.1}) is a rescaling scalar, unrelated to $c_{\mathrm{ref}}$ or $c_e$. (v) In Appendix~\ref{app:C1}, $e$ is an expert index in the MoE part and a weight-error vector in the counterexample. (vi) $F$ appears as $F(\widehat W;X_c,Y_{\mathrm{ref}})$ (Eq.~\eqref{eq:1}), $F(\widehat W)$ (Eq.~\eqref{eq:C1.1}), $F(Q,s)$ (\S\ref{sec:model}) and the inline $F(\alpha,\delta,Q)$ of \S\ref{sec:model}: one objective under four parameterizations, told apart by the dimension of the argument. Calligraphic letters $\mathcal C,\mathcal S,\mathcal A,\mathcal D,\mathcal N,\mathcal V$ and $\Omega$ denote sets or operators, never the plain-letter quantities $A$, $D$, $e$ or $E$.

\noindent\textbf{Two conventions for the sufficient statistics.} The three items of Eq.~\eqref{eq:2} may be divided by $T$ together to switch to a per-token average, which leaves the argmin unchanged; dividing only one of them no longer reproduces Eq.~\eqref{eq:1}. Candidates may also be generated with the damped $H_{\mathrm{prop}}=H_{\mathrm{raw}}+\lambda I$ ($\lambda\ge0$, a shrinkage of the Ledoit--Wolf type~\citep{ref24}) for numerical stability. They are compared and accepted under the frozen $H_{\mathrm{raw}}$, so every candidate is scored by the same objective. The second convention is what Appendix~\ref{app:C1} leans on when a cold expert's Hessian is rank deficient.

\section{Derivations and Proofs}
\label{app:proofs}

\subsection{Algebraic Expansion of the Objective and a Coupling Counterexample}
\label{app:C1}

\noindent\textbf{Quadratic expansion of Eq.~\eqref{eq:1}.} Substituting Eq.~\eqref{eq:2} into Eq.~\eqref{eq:1} and expanding gives
\begin{equation}
F(\widehat W)=\operatorname{tr}\!\big(\widehat W H_{\mathrm{raw}}\widehat W^\top\big)-2\langle R_{\mathrm{raw}},\widehat W\rangle_F+c_{\mathrm{ref}} .
\tag{C.1.1}\label{eq:C1.1}
\end{equation}

\noindent\textbf{The MoE expert case.} \S\ref{sec:model} states the solver for one linear layer and its actual input; the MoE case follows without change. Expert bucketing adds nothing beyond expert-wise sufficient statistics: each expert $e$ sees only its routed tokens, so $(H_e,R_e,c_e)$ follow Eq.~\eqref{eq:2} verbatim and the solver is unchanged. Because $H_e,R_e$ accumulate $T_e$ token terms rather than averaging them, hot experts weigh more, which matches the deployed total output error; averaging would target a different statistic. A rank-deficient $H_e$ for a cold expert ($T_e<n$) stalls inverse-based proposals, while acceptance (Eq.~\eqref{eq:7}) needs no $H_e^{-1}$: inversion stays on the proposal side, which already carries $\lambda I$ damping.

\noindent\textbf{Where the coupling comes from.} Eq.~\eqref{eq:1} sums over output rows, so rows with unshared scales are strictly decoupled and off-diagonal coupling lies among regions within one row. Two further sources couple through shared variables: 2D scale tiles tie rows together, and NVFP4's tensor-wide $\alpha$ aggregates all rows during profiling.

\noindent\textbf{The diagonal approximation cannot distinguish error-sign synergy.} For a row error $e=\widehat w-w$, $eH_{\mathrm{raw}}e^\top=\sum_i(H_{\mathrm{raw}})_{ii}e_i^2+2\sum_{i<j}(H_{\mathrm{raw}})_{ij}e_ie_j$. Dropping the cross term makes the criterion invariant to the sign pattern of $e$: with unit diagonal and off-diagonal $0.9$, $e_A=[1,1]$ and $e_B=[1,-1]$ both score $2$ diagonally but $3.8$ and $0.2$ fully. This is why $P(Q)_{gh}\neq0$ (Eq.~\eqref{eq:3}) has to be kept.

\noindent\textbf{Profiled relaxation.} Substituting $\alpha^*$ of Eq.~\eqref{eq:5} back into the scalar quadratic gives, for proposals and for the lower bound of Lemma~\ref{lem:3},
\begin{equation}
F^*(\delta,Q)=c_{\mathrm{ref}}-\frac{[b(Q)^\top\delta]_+^2}{\delta^\top P(Q)\delta}=c_{\mathrm{ref}}-\frac{[N]_+^2}{D}.
\tag{C.1.2}\label{eq:C1.2}
\end{equation}

\subsection{Supplementary Derivations for the Analytic Global Multiplier}
\label{app:C2}

\noindent\textbf{The $D=0$ branch of Lemma~\ref{lem:1}.} With $V=\sum_g\delta_g\bar Q_g$, $D=\lVert VX_c\rVert_F^2$ and $N=\langle Y_{\mathrm{ref}},VX_c\rangle_F$, so $D=0\Rightarrow N=0$; Cauchy--Schwarz gives $N^2\le c_{\mathrm{ref}}D$, hence $F^*\ge0$. Eq.~\eqref{eq:C1.2} is $0/0$ at $D=0$, so we set $F^*:=c_{\mathrm{ref}}$, which keeps the breakpoints of Appendix~\ref{app:C4} finite.

\noindent\textbf{Cost of a frozen multiplier.} For $D>0,N\ge0$, any frozen $\alpha_{\mathrm{frz}}$ pays exactly $F(\alpha_{\mathrm{frz}})-F^*=D(\alpha_{\mathrm{frz}}-\alpha^*)^2$; for $N<0$ the gap is $D\alpha_{\mathrm{frz}}^2-2N\alpha_{\mathrm{frz}}$, larger still. As functions of a common $\alpha_{\mathrm{frz}}$ these gaps can cross, so a frozen multiplier can reverse the ranking across candidates.

\begin{lemma}[Well-posedness of the fixed-code continuous relaxation]
\label{lem:2}
$b(Q)\perp\ker P(Q)$; consequently $\min_{s\ge0}\big(s^\top P(Q)s-2b(Q)^\top s\big)+c_{\mathrm{ref}}$ always has a finite minimum (possibly non-unique), and both Eq.~\eqref{eq:C1.2} and the relaxation direction $u=P(Q)^+b(Q)$ of Appendix~\ref{app:C4} ($P(Q)^+$ the Moore--Penrose pseudoinverse) are well posed.
\end{lemma}

\begin{proof}
By Eq.~\eqref{eq:3}, $u\in\ker P(Q)\Rightarrow b(Q)^\top u=0$. With $b=Pw$ the objective equals $(s-w)^\top P(s-w)-w^\top Pw+c_{\mathrm{ref}}$; along any ray $v\ge0$ it diverges if $v^\top Pv>0$ and is constant if $v\in\ker P$ (then $v^\top Pw=b^\top v=0$). No descending ray exists, so the minimum is finite and attained.
\end{proof}

\begin{proof}[Proof of Corollary~\ref{cor:1}]
The map $\alpha\mapsto c_{\mathrm{ref}}-2N\alpha+D\alpha^2$ is convex on $\alpha\ge0$, so its minimizer over the ordered finite set $\mathcal A_{\mathrm{art}}$ lies among the two neighbors of $\bar\alpha=N/D$: bracketing it when interior, degenerating to the nearest endpoint when outside, and to $\min\mathcal A_{\mathrm{art}}$ when $\bar\alpha\le0$ (the function is then non-decreasing).
\end{proof}

\noindent\textbf{Why bracket in the $\alpha$ space.} If the runtime stores $\gamma=1/\alpha$, convert to $\alpha$ before bracketing: Corollary~\ref{cor:1} holds only where the objective is a convex quadratic in the searched variable, whereas $g(\gamma)=c_{\mathrm{ref}}-2N/\gamma+D/\gamma^2$ is convex only for $\gamma\le3/(2\alpha^*)$, and adjacent FP32 $\alpha$ reciprocals are not adjacent in $\gamma$ (extra legalization). Bracket in $\alpha$, map back, legalize once.

\subsection{Supplementary Derivations for Exact Incremental Verification}
\label{app:C3}

\noindent\textbf{Profiled incremental scoring with the analytic multiplier.} Let the dequantized weight without the global factor be $V=\sum_g\delta_g\bar Q_g$, with $N=\langle R_{\mathrm{raw}},V\rangle_F$ and $D=\langle VH_{\mathrm{raw}},V\rangle_F$. If a local candidate changes $V$ to $V'=V+d$, then
\begin{equation}
N'=N+\langle R_{\mathrm{raw}},d\rangle_F,
\qquad
D'=D+2\langle VH_{\mathrm{raw}},d\rangle_F+\langle dH_{\mathrm{raw}},d\rangle_F .
\tag{C.3.1}\label{eq:C3.1}
\end{equation}
Eq.~\eqref{eq:C3.1} gives $[N']_+/D'$, then Eq.~\eqref{eq:6} compares adjacent deployable values under the true artifact objective.

\noindent\textbf{Increments of the intra-row Jacobi.} Let $\widehat v_i,r_i$ be row $i$ of $V,R_{\mathrm{raw}}$. For a legal move $d$ on a single region $g$, Eq.~\eqref{eq:C3.1} restricted to the row gives numerator $\langle r_i,d\rangle$ and denominator $2\langle d,\widehat v_iH_{\mathrm{raw}}\rangle+d(H_{\mathrm{raw}})_{gg}d^\top$. Combining all regions into a whole-row move $d^{\mathrm{row}}$:
\begin{equation}
\Delta N_{\mathrm{row}}=\langle r_i,d^{\mathrm{row}}\rangle,
\qquad
\Delta D_{\mathrm{row}}=2\langle d^{\mathrm{row}},\widehat v_iH_{\mathrm{raw}}\rangle+d^{\mathrm{row}}H_{\mathrm{raw}}(d^{\mathrm{row}})^\top .
\tag{C.3.2}\label{eq:C3.2}
\end{equation}
Only $\Delta D_{\mathrm{row}}$ needs verifying ($N$ linear); its quadratic form uses full $H_{\mathrm{raw}}$, counting all intra-row off-diagonals.

\noindent\textbf{Derivation of Eq.~\eqref{eq:8} by completing the square.} Fixing the rest of row $i$ and completing the square of Eq.~\eqref{eq:C1.1} in $x_j=\widehat w_{ij}$ gives $F_i=(H_{\mathrm{raw}})_{jj}(x_j-t_{ij})^2+\text{const}$; matching with the half-gradient $v_{ij}$ of Eq.~\eqref{eq:7} yields $t_{ij}=x_j-v_{ij}/(H_{\mathrm{raw}})_{jj}$. Substituting $x_j=\sigma_jq_{ij}$ and minimizing over $q_j\in\mathcal C_{\mathrm{E2M1}}$ gives Eq.~\eqref{eq:8} (nearest-neighbor since $\sigma_j>0$); $(H_{\mathrm{raw}})_{jj}=0$ columns keep their code. This is a per-coordinate optimum, not a joint one.

\noindent\textbf{Difference from GPTQ.} GPTQ propagates residuals forward once in Cholesky order; Eq.~\eqref{eq:8} is coordinate descent, recomputing the exact conditional optimum on the frozen objective. The term $v_{ij}/(\sigma_j(H_{\mathrm{raw}})_{jj})$ is exactly the residual compensation that drives codes away from naive rounding.

\subsection{Fixed-Code GaugeSweep Initialization}
\label{app:C4}

Under the continuous global-multiplier relaxation, with the full $Q$ fixed, Eq.~\eqref{eq:C1.2} satisfies
\begin{equation}
F^*(c\delta,Q)=F^*(\delta,Q),
\qquad
\alpha^*(c\delta,Q)=\alpha^*(\delta,Q)/c,
\quad c>0 .
\tag{C.4.1}\label{eq:C4.1}
\end{equation}
The invariance holds only in the relaxed problem: legalizing $c\delta$ onto E4M3 breaks it. The direction $u=P(Q)^+b(Q)$ (well-posed by Lemma~\ref{lem:2}) is clamped to $\min\mathcal S_{\mathrm{E4M3}}$ where non-positive, since $\mathbb R_{>0}^K$ excludes those; from $u>0$ define
\begin{equation}
\delta(c)=\operatorname{Round}_{\mathrm{E4M3}}(cu),
\tag{C.4.2}\label{eq:C4.2}
\end{equation}
so $\delta(c)$ changes only at E4M3 rounding breakpoints; sorting and scoring them by Eq.~\eqref{eq:C1.2} gives the exact optimum of this 1-D legalization orbit (size $O(K\lvert\mathcal S_{\mathrm{E4M3}}\rvert)$; Appendix~\ref{app:complexity}), still re-ranked finally by Eq.~\eqref{eq:6}.

Two rules are enforced at construction. \emph{Saturation}: $\operatorname{Round}_{\mathrm{E4M3}}(cu)$ saturates at $448$ and then goes non-finite, so the orbit is truncated there. \emph{Ties}: proportional components of $u$ flip together, so flips proceed one by one in ascending region index. The $D=0$ case is covered by $F^*:=c_{\mathrm{ref}}$. GaugeSweep initializes at fixed codes only: error feedback breaks the breakpoint structure (Figure~\ref{fig:1}(c)).

\subsection{Safe Screening of the Omitted Coupling (Theorem~\ref{thm:1})}
\label{app:C5}

Using only the top-$k$ edges per region is a heuristic ($k$ in Appendix~\ref{app:complexity}). To make the \emph{effect} of the sparsification auditable, fix $Q$, abbreviate $P=P(Q)$ and $b=b(Q)$, let $E=P-\widetilde P$, and maintain the half-gradient of the full objective in scale space,
\begin{equation}
r_s=Ps-b=\tfrac12\nabla_sF(Q,s).
\tag{C.5.1}\label{eq:C5.1}
\end{equation}
For a local move $d\in\mathbb R^K$ of the current scale vector $s$, the true increment and the increment that approximates only the quadratic interaction term are respectively
\begin{equation}
\Delta F_P(d)=2d^\top r_s+d^\top P d,
\qquad
\widetilde{\Delta F}(d)=2d^\top r_s+d^\top\widetilde P d .
\tag{C.5.2}\label{eq:C5.2}
\end{equation}
Both share $r_s$ from full $P$; only the quadratic term is approximated, the difference being $d_A^\top E_{AA}d_A$. $r_s$ updates incrementally ($O(K\lvert A\rvert)$), so dense $P$ is never materialized.

\begin{theorem}[Fixed-code safe screening]
\label{thm:1}
Fix the codes and maintain the half-gradient $r_s=Ps-b$ of the full objective. For any legal scale move $d$ supported on a set $A$, if $P=\widetilde P+E$ and $\rho_A\ge\lVert E_{AA}\rVert_2$, then
\begin{equation}
\bigl|\Delta F_P(d)-\widetilde{\Delta F}(d)\bigr|\le\rho_A\lVert d_A\rVert_2^2 .
\tag{C.5.3}\label{eq:C5.3}
\end{equation}
\end{theorem}

Three-way adjudication: $\widetilde{\Delta F}+\rho_A\lVert d_A\rVert^2<-\varepsilon$ certifies acceptance; $\min_{d\in\mathcal D_A}[\widetilde{\Delta F}-\rho_A\lVert d_A\rVert^2]\ge-\varepsilon$ over the submitted candidates $\mathcal D_A$ proves that $A$ holds no acceptable move; every other candidate is scored exactly by Eq.~\eqref{eq:C5.2}. With $\lvert A\rvert\le2$ the screen costs $O(1)$; a whole-row move ($\lvert A\rvert=K_{\mathrm{row}}$) needs the same $K_{\mathrm{row}}^2$ entries as exact scoring, so it is scored exactly.

Two properties follow. A wrong edge in the sparse graph costs recall and no more, since Eq.~\eqref{eq:1} adjudicates acceptance; and if screening plus exact enumeration cover $\mathcal N(z)$, no acceptable improvement inside it is missed. The second branch excludes only $\Delta F_P<-\varepsilon$, so a true improvement with $-\varepsilon\le\Delta F_P<0$ can be skipped, which is the reason Theorem~\ref{thm:3} delivers $\varepsilon$-local rather than local optimality.

\noindent\textbf{Scope.} Eq.~\eqref{eq:C5.3} covers fixed-code scale moves (changing $Q$ changes $P,b$) and MXFP4 or fixed-$\alpha$ NV. A candidate that re-solves the tensor-wide $\alpha^*$ is non-local in effective-scale space, leaves the quadratic of Eq.~\eqref{eq:C5.2}, and is scored by the full $(N,D)$ machinery of \S\ref{sec:m2}. The intra-row Jacobi submission is of this kind: its proposals use only $(H_{\mathrm{raw}})_{gg}$ and the whole-row move is then re-checked by Eq.~\eqref{eq:C3.2}.

\begin{proof}[Proof of Theorem~\ref{thm:1}]
By Eq.~\eqref{eq:C5.2}, $\Delta F_P(d)-\widetilde{\Delta F}(d)=d^\top(P-\widetilde P)d=d_A^\top E_{AA}d_A$; the spectral-norm-induced inequality $\lvert d_A^\top E_{AA}d_A\rvert\le\lVert E_{AA}\rVert_2\lVert d_A\rVert_2^2\le\rho_A\lVert d_A\rVert_2^2$ then gives Eq.~\eqref{eq:C5.3}.
\end{proof}

\noindent\textbf{Cheap $\rho_A$ and the symmetry precondition.} Gershgorin gives $\rho_A=\max_{i\in A}\sum_{j\in A}\lvert E_{ij}\rvert$ only when $E_{AA}$ is symmetric ($\lVert E_{AA}\rVert_2=\rho(E_{AA})$); for general matrices the row sum is not a spectral bound and one needs $\lVert E\rVert_2\le\sqrt{\lVert E\rVert_1\lVert E\rVert_\infty}$. $P$ symmetric plus symmetrized $\widetilde P$ keeps $E$ symmetric; directed top-$k$ without symmetrizing forces the fallback.

\subsection{Properties (Theorems~\ref{thm:2} and~\ref{thm:3}) and the Lower Bound from the Continuous Relaxation}
\label{app:C6}

The feasible set $\Omega$ is finite because E2M1/E8M0/E4M3 representations are. Define $\Phi(z)=F(z)$ for MX and $\Phi(z)=\min_{\alpha\in\mathcal A_{\mathrm{art}}}F(\alpha,z)$ for NV. The inner operation is a $\min$ rather than an argmin, so $\Phi$ is a function even when an argmin ties. $\Phi_{\min}=\min_\Omega\Phi$; $z^t$ = config after $t$-th acceptance.

\begin{theorem}[Finite termination]
\label{thm:2}
Every acceptance in Algorithm~\ref{alg:1} of Appendix~\ref{app:algo} satisfies $\Phi(z^{t+1})\le\Phi(z^t)-\varepsilon$, and the number of acceptances is finite: for $\varepsilon>0$ at most $\lceil(\Phi(z^0)-\Phi_{\min})/\varepsilon\rceil$, and for $\varepsilon=0$ at most $\lvert\Omega\rvert-1$, since $\Omega$ is finite and $\Phi$ decreases strictly along the acceptance sequence, so no visited configuration repeats. In both cases the algorithm terminates in finite time.
\end{theorem}

\begin{theorem}[$\varepsilon$-local optimality on the declared neighborhood]
\label{thm:3}
If, before termination, the algorithm completely rescans the neighborhood $\mathcal N(z)$ of Eq.~\eqref{eq:9} and loops until no candidate is accepted (the certificate phase of Algorithm~\ref{alg:1}), then the returned $z$ satisfies $\Phi(z)\le\Phi(z')+\varepsilon$ for all $z'\in\mathcal N(z)$. The four components differ in what a complete rescan requires. $\mathcal N_{\mathrm{co}}$, $\mathcal N_{\mathrm{pair}}$ and $\mathcal N_{\mathrm{code}}$ are finite sets enumerated from the Hamming structure of $z$, and when the radius $r$ of the proposal band $\mathcal V_{ig}$ is at least the alphabet size they cover all legal values. $\mathcal N_{\mathrm{row}}$ is generated from $z$ by the intra-row Jacobi rule of \S\ref{sec:m3}, at most one element per output row, and a complete rescan of it reruns the intra-row proposals together with the whole-row re-check until zero acceptances. Each component is determined by $z$ alone, so $\mathcal N(z)$ is a set-valued function of the current configuration.
\end{theorem}

\noindent\textbf{Remark (scope of Theorem~\ref{thm:3}).} $\mathcal N_{\mathrm{co}}$ and $\mathcal N_{\mathrm{row}}$ share one proposal batch, differing only in who adjudicates (exact item-by-item vs whole-row submission); the certificate must still score $\mathcal N_{\mathrm{co}}$ separately to cover single-region acceptances. $\mathcal N_{\mathrm{row}}$ ignores $\widetilde P$ (exact intra-row coupling) while $\mathcal N_{\mathrm{pair}}$ uses $\widetilde P$'s edges, so Theorem~\ref{thm:3} declares optimality on the sparse graph; dense-graph coverage rests on Appendix~\ref{app:C5}.

\begin{proof}[Proof of Theorems~\ref{thm:2} and~\ref{thm:3}]
Theorem~\ref{thm:2}: each acceptance drops $\Phi$ by $\ge\varepsilon$ above $\Phi_{\min}$; for $\varepsilon=0$, finite $\Omega$ plus strict decrease suffices. Theorem~\ref{thm:3}: zero-acceptance termination means $\Phi(z')\ge\Phi(z)-\varepsilon$ on $\mathcal N(z)$, else the loop would continue.
\end{proof}

\begin{lemma}[Lower bound from the continuous relaxation]
\label{lem:3}
Fix $Q$. For any feasible $(\delta,\alpha)$, by $\mathcal A_{\mathrm{art}}\subset\mathbb R_{>0}\subset\mathbb R_{\ge0}$ and Eq.~\eqref{eq:C1.2},
\begin{equation}
F^*(\delta,Q)=\min_{\alpha'\ge0}F(\alpha',\delta,Q)\;\le\;\min_{\alpha'\in\mathcal A_{\mathrm{art}}}F(\alpha',\delta,Q)=\Phi(z),
\tag{C.6.1}\label{eq:C6.1}
\end{equation}
so $\min_\delta F^*\le\min_z\Phi$; relaxing $\delta$ to $\mathbb R_{\ge0}^K$ (finite by Lemma~\ref{lem:2}) yields a weaker closed-form bound, and the MX case is analogous. The bound is fixed-code: it underlies the profiled proposals of \S\ref{sec:m1} and has to be re-formed whenever $Q$ changes.
\end{lemma}

\noindent\textbf{Boundaries of the guarantees.} The proofs give monotone decrease per acceptance, finite termination, $\varepsilon$-local optimality on the declared neighborhood, and no wrongly skipped acceptable fixed-code move (Eq.~\eqref{eq:C5.3}). The guarantees do not extend to global optimality, completeness of the code proposals, monotone held-out loss, or batch-independent convergence. The variables are finite deployed configurations, so convergence here means finite termination plus discrete neighborhood optimality, not $\lVert\nabla F\rVert\to0$. A global statement needs a tiny oracle, full small-superblock enumeration, or a closed branch-and-bound gap (Lemma~\ref{lem:3}).

\section{Complexity and Memory}
\label{app:complexity}

Symbols: $T$ calibration tokens, $B$ input width of one move, $L$ candidates retained per block, $K_{\mathrm{row}}$ regions per output row, $\bar B=n/K_{\mathrm{row}}$, $k$ edges retained per region in $\widetilde P$, $r$ proposal-band radius ($\lvert\mathcal V_{ig}\rvert\le2r+1$, $r=1$ in production). We list only the dominant terms; per-candidate bookkeeping ($O(1)$ coordinate, $O(L^2)$ pair, $O(K\lvert A\rvert)$ $r_s$ update) is omitted.

\begin{itemize}[leftmargin=*,itemsep=2pt,topsep=2pt]
\item \textbf{One-time statistics.} Forming $H_{\mathrm{raw}},R_{\mathrm{raw}}$ costs $O(n^2T+mnT)$; the initial half-gradients $v_i=\widehat W H_{\mathrm{raw}}$ cost $O(mn^2)$ and are maintained incrementally by Eq.~\eqref{eq:7} afterwards.
\item \textbf{Per-row coupling.} Forming $P(Q),b(Q)$ for one output row costs $O(n^2)$ (a single entry $O(\lvert g\rvert\lvert h\rvert)$); a width-$B$ candidate scores in $O(B^2)$ via the support restriction of Eq.~\eqref{eq:7}, with no $X_c,Y_{\mathrm{ref}}$ resident.
\item \textbf{Intra-row proposals.} The Jacobi batch over $K_{\mathrm{row}}$ regions costs $O(n^2+K_{\mathrm{row}}r^2\bar B^2)$ per output row (the two row matvecs are shared; proposal count is low-order), and the whole-row submission one $O(n^2)$ quadratic form.
\item \textbf{Updates and verification.} Accepting a width-$B$ move updates $v$ in $O(Bn)$ per affected row; exact $\Phi$ recomputation is $O(mn^2)$ by Eq.~\eqref{eq:1}, or $O(mn)$ reusing cached $v_i$.
\item \textbf{Memory.} Explicit $H_{\mathrm{raw}}$ is $O(n^2)$ ($\approx64$ MiB at $n=4096$, FP32) and $R_{\mathrm{raw}}$ $O(mn)$; row caches $\widehat w_i,v_i$ are $O(n)$ per active row (avoiding the $O(mT)$ residual); $\widetilde P$ stores $O(Kk)$ edges; the GaugeSweep orbit (Appendix~\ref{app:C4}) has $O(K\lvert\mathcal S_{\mathrm{E4M3}}\rvert)$ intervals, once at fixed-code init.
\end{itemize}

A single-row $P$ costs $O(n^2)$, not $O(K_{\mathrm{row}}^2)$: one entry already costs $O(\bar B^2)$ (Eq.~\eqref{eq:3}), so all $K_{\mathrm{row}}^2$ entries sum to $O(n^2)$, and the cheaper-looking $O(K_{\mathrm{row}}^2)$ count presupposes materialized $\bar Q_gX_c$, whose inner products cost $O(nT)$ each. Recomputing $\Phi$ is a trade-off: direct recomputation by Eq.~\eqref{eq:1} costs $O(mn^2)$, while the cached-$v_i$ route costs $O(mn)$ and assumes $v_i$ has not drifted, so a full refresh runs periodically. In practice we stream by output row or scale-sharing tile instead of materializing $P(Q)$ for all rows.

\section{Implementation-Agnostic Artifact Semantics}
\label{app:artifact}

CHALICE does not depend on a particular codebase: an implementation needs five interfaces. They are (i) the legal code and scale codec of the target format with a declared rounding mode, the $\Pi_{\mathcal C}/\Pi_{\mathcal S}$ of \S\ref{sec:model} (round-to-nearest-even, saturation out of range, rejection of non-finite values); (ii) the frozen $(H_{\mathrm{raw}},R_{\mathrm{raw}},c_{\mathrm{ref}})$ under one normalization; (iii) a proposal generator, for which any of the algorithms of Appendix~\ref{sec:related} will do; (iv) the dequantization map of a complete configuration; (v) an exact verifier consistent with Eq.~\eqref{eq:1}. A generator such as GPTQ or GPTAQ brings its own damped statistics; the acceptance objective stays out of its reach. Legalization is part of the semantics, so a candidate is accepted only after it is fully legalized, and a global field shared across tensors or layers aggregates $N,D$ over the same scope (the $N,D$ of \S\ref{sec:m1}). When the runtime stores the NV global multiplier as the inverse field $\gamma=1/\alpha$, convert it to $\alpha$ before bracketing by Corollary~\ref{cor:1}: the objective is convex in $\gamma$ only near the optimum, and the reciprocals of two adjacent FP32 $\alpha$ values are generally not adjacent representable $\gamma$ values (Appendix~\ref{app:C2}).

\section{Full Pseudocode of Algorithm~\ref{alg:1} and the Three Required Guards}
\label{app:algo}

\noindent\textbf{Algorithm~\ref{alg:1}: the CHALICE coupled sweep.} Inputs: the frozen statistics $(H_{\mathrm{raw}},R_{\mathrm{raw}},c_{\mathrm{ref}})$, a legal initial quantization configuration $z^0$, a deterministic candidate order, and the acceptance tolerance $\varepsilon$. The conventions for $z$, $\Phi$, and $\varepsilon$ are in \S\ref{sec:m3}.

In the pseudocode, \texttt{CanonicalizeAndProfileArtifact(z0)} means three steps: legalize the initial parameters per the $\Pi_{\mathcal C}/\Pi_{\mathcal S}$ of \S\ref{sec:model}; if the runtime stores the NV global multiplier as an inverse field, first convert it to the effective $\alpha$ defined in \S\ref{sec:model}; then re-profile per Eq.~\eqref{eq:6}. \texttt{Candidates(z)} is always a finite subset of the $\mathcal N(z)$ of Eq.~\eqref{eq:9}.

\par\vspace{2pt}
\refstepcounter{algorithm}\label{alg:1}%
\noindent\rule{\linewidth}{0.5pt}\par\nobreak
{\footnotesize\noindent\textbf{Algorithm~\thealgorithm}~~\textbf{CHALICE coupled sweep.}}\par\nobreak
\vspace{1pt}
\noindent\rule{\linewidth}{0.2pt}\par\nobreak
{\footnotesize
\begin{algorithmic}[1]
\STATE $z \gets \text{\textsc{CanonicalizeAndProfileArtifact}}(z^0)$ \COMMENT{NV profiled by Eq.~\eqref{eq:6}; see the conventions above}
\STATE $\Phi \gets \text{\textsc{ExactFrozenQuadraticObjective}}(z)$ \COMMENT{direct recomputation of Eq.~\eqref{eq:1}}
\REPEAT
    \STATE $accepted \gets \mathbf{false}$ \COMMENT{one sweep}
    \STATE build / update the declared neighborhood $\mathcal N(z)$ by Eq.~\eqref{eq:9}
    \FOR{each finite proposal batch $\text{\textsc{Candidates}}(z)\subseteq\mathcal N(z)$ in deterministic order}
        \STATE legalize every proposal by $\Pi_{\mathcal C}/\Pi_{\mathcal S}$ (\S\ref{sec:model})
        \STATE for NV, profile the deployable global field by Eq.~\eqref{eq:6} \COMMENT{analytic multiplier}
        \STATE score every candidate with the same frozen quadratic objective \COMMENT{incremental verifier; Eqs.~\eqref{eq:7}--\eqref{eq:8}}
        \STATE $z_{\mathrm{best}} \gets$ deterministic argmin over the candidates and the current configuration
        \IF{$\Phi(z_{\mathrm{best}}) < \Phi(z) - \varepsilon$}
            \STATE $z \gets z_{\mathrm{best}}$
            \STATE update the verifier state incrementally by Eqs.~\eqref{eq:7}--\eqref{eq:8} \COMMENT{with periodic exact refresh by Eq.~\eqref{eq:1}}
            \STATE $accepted \gets \mathbf{true}$
        \ENDIF
    \ENDFOR
    \STATE $z_{\mathrm{cand}} \gets$ refresh codes (GPTQ / GPTAQ / PiSO / DecoupleQ proposal) and re-legalize \COMMENT{$\dagger$}
    \STATE for NV, profile the deployable global field of $z_{\mathrm{cand}}$ by Eq.~\eqref{eq:6}
    \IF{$\Phi(z_{\mathrm{cand}}) < \Phi(z) - \varepsilon$}
        \STATE $z \gets z_{\mathrm{cand}}$
        \STATE update the verifier state incrementally by Eqs.~\eqref{eq:7}--\eqref{eq:8}
        \STATE $accepted \gets \mathbf{true}$
    \ELSE
        \STATE discard $z_{\mathrm{cand}}$
    \ENDIF
\UNTIL{$accepted$ is false \textbf{or} the external budget is exhausted}
\IF{a neighborhood-optimality certificate is requested}
    \REPEAT
        \STATE enumerate $\mathcal N(z)$ exhaustively, score under Eq.~\eqref{eq:1} / Eq.~\eqref{eq:6} \COMMENT{must loop until zero acceptances, or the certificate does not hold for the returned $z$}
        \STATE accept any $z'\in\mathcal N(z)$ with $\Phi(z') < \Phi(z) - \varepsilon$
    \UNTIL{no candidate is accepted}
\ENDIF
\RETURN the packed quantized configuration and its directly recomputed objective
\end{algorithmic}}
\vspace{1pt}
\noindent\rule{\linewidth}{0.5pt}\par

Three details of the pseudocode are needed for the guarantees of Appendix~\ref{app:C6}. (i) \emph{The guarded code refresh} ($\dagger$): the refresh comes from an external generator whose internal surrogate disagrees with the frozen objective, so its output stays a candidate until Eq.~\eqref{eq:1} adjudicates it; without the guard, a sweep in which no scale move was accepted would return that unvalidated configuration, $\Phi$ could rise, and the monotonicity premise of Theorem~\ref{thm:2} would fail. (ii) \emph{The certificate phase is a \texttt{repeat}--\texttt{until} loop, not a single enumeration}: once the rescan accepts a move, $z$ has changed and the certificate has to hold anew. (iii) \emph{The verifier state moves by exact increments} (Eqs.~\eqref{eq:7}--\eqref{eq:8}), so an acceptance costs one incremental update, while \texttt{Phi(z\_best)} is recomputed directly by Eq.~\eqref{eq:1} to absorb the floating-point drift noted in \S\ref{sec:m2}.

\end{document}

%% file: math_commands.tex
\usepackage{amsmath,amsfonts,bm}

\def\eqref#1{equation~\ref{#1}}

\def\1{\bm{1}}

\DeclareMathAlphabet{\mathsfit}{\encodingdefault}{\sfdefault}{m}{sl}
\SetMathAlphabet{\mathsfit}{bold}{\encodingdefault}{\sfdefault}{bx}{n}



%% file: chalice.bib
@misc{ref1,
      title={Search Your Block Floating Point Scales!},
      author={Tanmaey Gupta and Hayden Prairie and Xiaoxia Wu and Reyna Abhyankar and Qingyang Wu and Austin Silveria and Pragaash Ponnusamy and Jue Wang and Ben Athiwaratkun and Leon Song and Tri Dao and Daniel Y. Fu and Chris De Sa},
      year={2026},
      eprint={2605.12464},
      archivePrefix={arXiv},
      primaryClass={cs.LG},
      url={https://arxiv.org/abs/2605.12464},
      note={MLSys 2026}
}

@misc{ref2,
      title={ScaleSweep: Accurate NVFP4 Post-Training Quantization of LLMs via Block Scale Initialization},
      author={Li Lin and Xiaojun Wan},
      year={2026},
      eprint={2606.07618},
      archivePrefix={arXiv},
      primaryClass={cs.LG},
      url={https://arxiv.org/abs/2606.07618}
}

@misc{ref3,
      title={SOAR: Scale Optimization for Accurate Reconstruction in NVFP4 Quantization},
      author={Chengzhu Bao and Xianglong Yan and Zhiteng Li and Guangshuo Qin and Guanghua Yu and Yulun Zhang},
      year={2026},
      eprint={2605.12245},
      archivePrefix={arXiv},
      primaryClass={cs.LG},
      url={https://arxiv.org/abs/2605.12245}
}

@misc{ref4,
      title={Optimal Post-Training Quantization Scales and Where to Find Them},
      author={Juan Amboage and Pablo Monteagudo-Lago and Ian Colbert and Giuseppe Franco and Nicholas Fraser},
      year={2026},
      eprint={2606.10890},
      archivePrefix={arXiv},
      primaryClass={cs.LG},
      url={https://arxiv.org/abs/2606.10890}
}

@misc{ref5,
      title={FOCUS: FP4 Optimization via Coupled-Relaxation and Dual-Granularity Scaling},
      author={Xianglong Yan and Hong Liu and Chengzhu Bao and Tianao Zhang and Guanghua Yu and Jianchen Zhu and Yulun Zhang},
      year={2026},
      eprint={2608.01847},
      archivePrefix={arXiv},
      primaryClass={cs.AI},
      url={https://arxiv.org/abs/2608.01847}
}

@misc{ref6,
      title={Two-Stage Grid Optimization for Group-wise Quantization of LLMs},
      author={Junhan Kim and Gukryeol Lee and Seungwoo Son and Jeewook Kim and Yongkweon Jeon},
      year={2026},
      eprint={2602.02126},
      archivePrefix={arXiv},
      primaryClass={cs.LG},
      url={https://arxiv.org/abs/2602.02126}
}

@misc{ref7,
      title={decoupleQ: Towards 2-bit Post-Training Uniform Quantization via decoupling Parameters into Integer and Floating Points},
      author={Yi Guo and Fanliu Kong and Xiaoyang Li and Hui Li and Wei Chen and Xiaogang Tian and Jinping Cai and Yang Zhang and Shouda Liu},
      year={2024},
      eprint={2404.12759},
      archivePrefix={arXiv},
      primaryClass={cs.LG},
      url={https://arxiv.org/abs/2404.12759}
}

@misc{ref8,
      title={Bridging the Gap Between Promise and Performance for Microscaling FP4 Quantization},
      author={Vage Egiazarian and Roberto L. Castro and Denis Kuznedelev and Andrei Panferov and Eldar Kurtic and Shubhra Pandit and Alexandre Marques and Mark Kurtz and Saleh Ashkboos and Torsten Hoefler and Dan Alistarh},
      year={2026},
      eprint={2509.23202},
      archivePrefix={arXiv},
      primaryClass={cs.LG},
      url={https://arxiv.org/abs/2509.23202},
      note={ICLR 2026}
}

@misc{ref9,
      title={Four Over Six: More Accurate NVFP4 Quantization with Adaptive Block Scaling},
      author={Jack Cook and Junxian Guo and Guangxuan Xiao and Yujun Lin and Keith Wyss and Mahdi Nazemi and Asit Mishra and Carlo del Mundo and Tijmen Blankevoort and Song Han},
      year={2026},
      eprint={2512.02010},
      archivePrefix={arXiv},
      primaryClass={cs.CL},
      url={https://arxiv.org/abs/2512.02010}
}

@InProceedings{ref10,
  author    = {Idelbayev, Yerlan and Molchanov, Pavlo and Shen, Maying and Yin, Hongxu and Carreira-Perpinan, Miguel A. and Alvarez, Jose M.},
  title     = {Optimal Quantization Using Scaled Codebook},
  booktitle = {Proceedings of the IEEE/CVF Conference on Computer Vision and Pattern Recognition (CVPR)},
  month     = {June},
  year      = {2021},
  pages     = {12095-12104}
}

@misc{ref11,
      title={GPTQ: Accurate Post-Training Quantization for Generative Pre-trained Transformers},
      author={Elias Frantar and Saleh Ashkboos and Torsten Hoefler and Dan Alistarh},
      year={2023},
      eprint={2210.17323},
      archivePrefix={arXiv},
      primaryClass={cs.LG},
      url={https://arxiv.org/abs/2210.17323},
      note={ICLR 2023}
}

@misc{ref12,
      title={RAPQ: Rescuing Accuracy for Power-of-Two Low-bit Post-training Quantization},
      author={Hongyi Yao and Pu Li and Jian Cao and Xiangcheng Liu and Chenying Xie and Bingzhang Wang},
      year={2022},
      eprint={2204.12322},
      archivePrefix={arXiv},
      primaryClass={cs.CV},
      url={https://arxiv.org/abs/2204.12322},
      note={IJCAI 2022}
}

@misc{ref13,
      title={Microscaling Data Formats for Deep Learning},
      author={Bita Darvish Rouhani and Ritchie Zhao and Ankit More and Mathew Hall and Alireza Khodamoradi and Summer Deng and Dhruv Choudhary and Marius Cornea and Eric Dellinger and Kristof Denolf and Stosic Dusan and Venmugil Elango and Maximilian Golub and Alexander Heinecke and Phil James-Roxby and Dharmesh Jani and Gaurav Kolhe and Martin Langhammer and Ada Li and Levi Melnick and Maral Mesmakhosroshahi and Andres Rodriguez and Michael Schulte and Rasoul Shafipour and Lei Shao and Michael Siu and Pradeep Dubey and Paulius Micikevicius and Maxim Naumov and Colin Verrilli and Ralph Wittig and Doug Burger and Eric Chung},
      year={2023},
      eprint={2310.10537},
      archivePrefix={arXiv},
      primaryClass={cs.LG},
      url={https://arxiv.org/abs/2310.10537}
}

@misc{ref14,
      title={Alternating Direction Method of Multipliers for Quantization},
      author={Tianjian Huang and Prajwal Singhania and Maziar Sanjabi and Pabitra Mitra and Meisam Razaviyayn},
      year={2021},
      eprint={2009.03482},
      archivePrefix={arXiv},
      primaryClass={math.OC},
      url={https://arxiv.org/abs/2009.03482}
}

@misc{ref15,
      title={NVIDIA TensorRT Model Optimizer: Local-Hessian Weight Scaling for NVFP4},
      author={{NVIDIA}},
      year={2026},
      howpublished={\url{https://nvidia.github.io/Model-Optimizer/announcements/local-hessian.html}},
      note={Software documentation}
}

@misc{ref16,
      title={Qwantize: Optimal Quantization Methods for Block-Scaled Formats},
      author={Ayghri},
      year={2026},
      howpublished={\url{https://github.com/ayghri/qwantize}},
      note={Software documentation}
}

@misc{ref17,
      title={GGUF: GPT-Generated Unified Format Specification (K-quant Superblock Layout)},
      author={{ggml-org}},
      year={2025},
      howpublished={\url{https://github.com/ggml-org/gguf}},
      note={Format specification}
}

@misc{ref18,
      title={llama.cpp Quantization Format Documentation},
      author={{ggml-org}},
      year={2025},
      howpublished={\url{https://github.com/ggml-org/llama.cpp/blob/master/tools/quantize/README.md}},
      note={Software documentation}
}

@misc{ref19,
      title={MoEQuant: Enhancing Quantization for Mixture-of-Experts Large Language Models via Expert-Balanced Sampling and Affinity Guidance},
      author={Xing Hu and Zhixuan Chen and Dawei Yang and Zukang Xu and Chen Xu and Zhihang Yuan and Sifan Zhou and Jiangyong Yu},
      year={2025},
      eprint={2505.03804},
      archivePrefix={arXiv},
      primaryClass={cs.LG},
      url={https://arxiv.org/abs/2505.03804},
      note={ICML 2025}
}

@misc{ref20,
      title={EAQuant: Enhancing Post-Training Quantization for MoE Models via Expert-Aware Optimization},
      author={Zhongqian Fu and Tianyi Zhao and Ning Ding and Xianzhi Yu and Xiaosong Li and Yehui Tang and Yunhe Wang},
      year={2026},
      eprint={2506.13329},
      archivePrefix={arXiv},
      primaryClass={cs.CL},
      url={https://arxiv.org/abs/2506.13329}
}

@misc{ref21,
      title={VEQ: Modality-Adaptive Quantization for MoE Vision-Language Models},
      author={Guangshuo Qin and Zhiteng Li and Zheng Chen and Weihang Zhang and Linghe Kong and Yulun Zhang},
      year={2026},
      eprint={2602.01037},
      archivePrefix={arXiv},
      primaryClass={cs.CV},
      url={https://arxiv.org/abs/2602.01037}
}

@misc{ref22,
      title={GPTAQ: Efficient Finetuning-Free Quantization for Asymmetric Calibration},
      author={Yuhang Li and Ruokai Yin and Donghyun Lee and Shiting Xiao and Priyadarshini Panda},
      year={2025},
      eprint={2504.02692},
      archivePrefix={arXiv},
      primaryClass={cs.LG},
      url={https://arxiv.org/abs/2504.02692},
      note={ICML 2025}
}

@misc{ref23,
      title={Rethinking Residual Errors in Compensation-based LLM Quantization},
      author={Shuaiting Li and Juncan Deng and Kedong Xu and Rongtao Deng and Hong Gu and Minghan Jiang and Haibin Shen and Kejie Huang},
      year={2026},
      eprint={2604.07955},
      archivePrefix={arXiv},
      primaryClass={cs.LG},
      url={https://arxiv.org/abs/2604.07955},
      note={ICLR 2026}
}

@misc{llama3,
      title={The {Llama} 3 Herd of Models},
      author={{Llama Team, AI @ Meta}},
      year={2024},
      eprint={2407.21783},
      archivePrefix={arXiv},
      primaryClass={cs.AI},
      url={https://arxiv.org/abs/2407.21783}
}

@misc{qwen35,
      title={Qwen3.5: Towards Native Multimodal Agents},
      author={{Qwen Team}},
      year={2026},
      url={https://qwen.ai/blog?id=qwen3.5},
      note={Model release}
}

@misc{qwen38,
      title={On the Design of {Qwen3.8-Next} Architecture: Evaluation, Efficiency, and Training Stability},
      author={Zihan Qiu and Zekun Wang and Xiao Li and Yanpeng Li and Yang Xu and Yixuan Wang and Huaqing Zhang and Rui Men and Bochao Mao and Chengruidong Zhang and Fan Zhou and Hao Luo and Haofeng Huang and Haoran Lian and Haoyan Huang and Hongqing Chen and Jianwei Zhang and Jing Xu and Junjie Wang and Langshi Chen and Liangyu Wang and Linlang Jiang and Man Yuan and Minmin Sun and Peng Jin and Siqi Zhang and Siyu Wang and Xingzhang Ren and Yakai Wang and Yi Zhang and Yiming Dong and Yizhong Cao and Yubo Ma and Yunfei Mao and Bo Zheng and Dayiheng Liu},
      year={2026},
      eprint={2608.30320},
      archivePrefix={arXiv},
      primaryClass={cs.CL},
      url={https://arxiv.org/abs/2608.30320}
}

@misc{wikitext,
      title={Pointer Sentinel Mixture Models},
      author={Stephen Merity and Caiming Xiong and James Bradbury and Richard Socher},
      year={2016},
      eprint={1609.07843},
      archivePrefix={arXiv},
      primaryClass={cs.CL},
      url={https://arxiv.org/abs/1609.07843},
      note={WikiText-2 benchmark}
}

@misc{arc,
      title={Think you have Solved Question Answering? A New Dataset for Elementary-Level Science Questions},
      author={Peter Clark and Isaac Cowhey and Oren Etzioni and Tushar Khot and Ashish Sabharwal and Carissa Schoenick and Oyvind Tafjord},
      year={2018},
      eprint={1803.05457},
      archivePrefix={arXiv},
      primaryClass={cs.CL},
      url={https://arxiv.org/abs/1803.05457},
      note={ARC-Challenge / ARC-Easy}
}

@misc{hellaswag,
      title={{HellaSwag}: Can a Machine Really Finish Your Sentence?},
      author={Rowan Zellers and Ari Holtzman and Yonatan Bisk and Ali Farhadi and Yejin Choi},
      year={2019},
      eprint={1905.07830},
      archivePrefix={arXiv},
      primaryClass={cs.CL},
      url={https://arxiv.org/abs/1905.07830},
      note={ACL 2019}
}

@misc{piqa,
      title={{PIQA}: Reasoning about Physical Commonsense in Natural Language},
      author={Yonatan Bisk and Rowan Zellers and Ronan Le Bras and Jianfeng Gao and Yejin Choi},
      year={2019},
      eprint={1911.11641},
      archivePrefix={arXiv},
      primaryClass={cs.CL},
      url={https://arxiv.org/abs/1911.11641},
      note={AAAI 2020}
}

@misc{mmlu,
      title={Measuring Massive Multitask Language Understanding},
      author={Dan Hendrycks and Collin Burns and Steven Basart and Andy Zou and Mantas Mazeika and Dawn Song and Jacob Steinhardt},
      year={2021},
      eprint={2009.03300},
      archivePrefix={arXiv},
      primaryClass={cs.CY},
      url={https://arxiv.org/abs/2009.03300},
      note={ICLR 2021}
}

@misc{gpqa,
      title={{GPQA}: A Graduate-Level Google-Proof Q\&A Benchmark},
      author={David Rein and Betty Li Hou and Asa Cooper Stickland and Jackson Petty and Richard Yuanzhe Pang and Julien Dirani and Julian Michael and Samuel R. Bowman},
      year={2023},
      eprint={2311.12022},
      archivePrefix={arXiv},
      primaryClass={cs.AI},
      url={https://arxiv.org/abs/2311.12022},
      note={GPQA-Diamond}
}

@misc{aime25,
      title={American Invitational Mathematics Examination ({AIME}) 2025},
      author={Zhang, Yifan and Math-AI Team},
      year={2025},
      url={https://huggingface.co/datasets/math-ai/aime25},
      note={AIME25 benchmark}
}

@article{ref24,
  title={A well-conditioned estimator for large-dimensional covariance matrices},
  volume={88},
  ISSN={0047-259X},
  url={http://dx.doi.org/10.1016/S0047-259X(03)00096-4},
  DOI={10.1016/s0047-259x(03)00096-4},
  number={2},
  journal={Journal of Multivariate Analysis},
  publisher={Elsevier BV},
  author={Ledoit, Olivier and Wolf, Michael},
  year={2004},
  month={Feb},
  pages={365--411}
}

@misc{ref26,
      title={{QuaRot}: Outlier-Free 4-Bit Inference in Rotated {LLMs}},
      author={Saleh Ashkboos and Amirkeivan Mohtashami and Maximilian L. Croci and Bo Li and Pashmina Cameron and Martin Jaggi and Dan Alistarh and Torsten Hoefler and James Hensman},
      year={2024},
      eprint={2404.00456},
      archivePrefix={arXiv},
      primaryClass={cs.LG},
      note={NeurIPS 2024}
}

@misc{ref27,
      title={{SpinQuant}: {LLM} Quantization with Learned Rotations},
      author={Zechun Liu and Changsheng Zhao and Igor Fedorov and Bilge Soran and Dhruv Choudhary and Raghuraman Krishnamoorthi and Vikas Chandra and Yuandong Tian and Tijmen Blankevoort},
      year={2024},
      eprint={2405.16406},
      archivePrefix={arXiv},
      primaryClass={cs.LG},
      note={ICLR 2025}
}

@misc{ref25,
      title={{H-Scale: Hessian-Guided Scale Refinement for NVFP4 Sub-Byte LLM Inference}},
      author={Hao Yu and Zheng Li and Dayiheng Liu and Jianwei Zhang},
      year={2026},
      eprint={2608.28113},
      archivePrefix={arXiv},
      primaryClass={cs.LG},
      url={https://arxiv.org/abs/2608.28113}
}
